\documentclass[peerreview]{atlas-report}
\usepackage{cite}
\usepackage{url}
\usepackage[utf8]{inputenc}
\usepackage[T1]{fontenc}
\usepackage{booktabs}
\usepackage{graphicx}
\graphicspath{{figures/}}
\usepackage[table]{xcolor}
\usepackage{fancyhdr}
\usepackage{tabularx}
\usepackage{array}
\usepackage{placeins}
\usepackage[hidelinks]{hyperref}
\usepackage{multirow}

\definecolor{lgred}{HTML}{A50034}
\definecolor{lggray}{HTML}{6B6B6B}

\newcommand{\reporttitle}{Atlas-Patent:\\Building a High-Fidelity Agentic Search System for Patent Practice}
\newcommand{\reportshorttitle}{Atlas-Patent Technical Report}
\newcommand{\techlead}{\textsuperscript{$\diamondsuit$}}
\newcommand{\lableader}{\textsuperscript{$\clubsuit$}}
\newcommand{\teamlead}{\textsuperscript{$\spadesuit$}}
\newcommand{\reportauthors}{Inhyuk~Cho, Ji~Yong~Cho, Sungik~Choi, Jaeyeon~Kihm, Geon-Hyeong~Kim, Jaeyoung~Kim, Jihyuk~Kim\techlead, Juyeon~Kim, Yu~Jin~Kim, Moontae~Lee\lableader, Joongbo~Shin, June~Yong~Yang\techlead, Kanghoon~Yoon}
\newcommand{\reportaffiliation}{Team Atlas, Superintelligence Lab, LG AI Research}
\newcommand{\ipauthors}{%
Daeseong~Kim, Jimin~Park, Kyungjae~Yoo\teamlead}
\newcommand{\ipaffiliation}{%
Intellectual Property Team, LG AI Research}
\newcommand{\corecontrib}{*}
\newcommand{\contribauthors}{%
Mingu~Chae\textsuperscript{2\corecontrib}, Jinyoung~Chang\textsuperscript{4}, Inhmm~Cho\textsuperscript{3}, Younghwan~Kang\textsuperscript{3}, %
Changhoon~Kim\textsuperscript{4}, Dongil~Kim\textsuperscript{1}, Miryeong~Kim\textsuperscript{1\corecontrib}, Moonju~Kim\textsuperscript{2}, %
Myunghoon~Kim\textsuperscript{5}, Suyoung~Kim\textsuperscript{2}, Yonghwan~Kim\textsuperscript{3}, Junghoon~Lee\textsuperscript{2\corecontrib}, %
Minsoo~Park\textsuperscript{1}, Jaehyeong~Woo\textsuperscript{1}, Hyun-sik~Yoon\textsuperscript{4}, Jonggeun~Yun\textsuperscript{5}}
\newcommand{\contribaffiliation}{%
\textsuperscript{1}\,IP Lab Patent Law Firm, %
\textsuperscript{2}\,LEPLUS Patent Law Firm, %
\textsuperscript{3}\,HANA IP Law Firm, %
\textsuperscript{4}\,Shin \& Kim LLC, %
\textsuperscript{5}\,Yulchon LLC}

\newcommand{\reportdate}{December 9, 2026}
\newcommand{\reportnumber}{LGAI-ATLAS-TR-01}

\newcolumntype{L}[1]{>{\raggedright\arraybackslash}p{#1}}
\newcolumntype{Y}{>{\raggedright\arraybackslash}X}

\fancypagestyle{lgai}{%
  \fancyhf{}%
  \fancyhead[L]{\includegraphics[height=0.42cm]{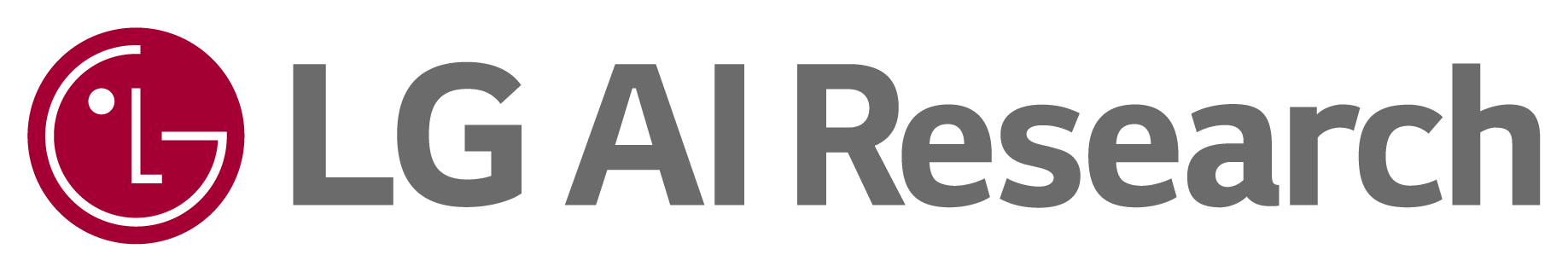}}%
  \fancyhead[R]{\footnotesize\color{lggray}\reportshorttitle}%
  \fancyfoot[L]{\footnotesize\color{lggray}\reportnumber}%
  \fancyfoot[R]{\footnotesize\color{lggray}\thepage}%
}
\fancypagestyle{lgaicover}[lgai]{%
  \fancyfoot[L]{\footnotesize\color{lggray}\reportnumber}%
  \fancyfoot[R]{\footnotesize\color{lggray}\reportdate}%
}
\begin{document}

\begin{titlepage}
\thispagestyle{lgaicover}

\vspace*{1.5em}

\begin{flushleft}
  {\Huge\bfseries \reporttitle\par}

  \vspace{2em}

  {\large \reportauthors\par}
  \vspace{0.3em}
  {\normalsize\color{lggray} \reportaffiliation\par}

  \vspace{1em}

  {\large \ipauthors\par}
  \vspace{0.3em}
  {\normalsize\color{lggray} \ipaffiliation\par}

  \vspace{1em}

  {\normalsize\bfseries Contributing Patent Professionals\par}
  \vspace{0.3em}
  {\normalsize \contribauthors\par}
  \vspace{0.3em}
  {\small\color{lggray} \contribaffiliation\par}
  \vspace{0.2em}
  {\small\color{lggray} \corecontrib\,Core Practitioner Contributors\par}
\end{flushleft}

\vspace{2em}

\begin{center}
  {\large\bfseries Abstract}
\end{center}
\vspace{0.6em}

\noindent
We introduce \textbf{Atlas-Patent}, a high-fidelity agentic search system that we developed and deployed to support complex, constraint-driven searches in patent practice. Here, \emph{fidelity} goes beyond conventional retrieval precision: it refers to faithful adherence to user-specified constraints, judgments grounded in the original source text, and verifiable supporting evidence. In this report, we trace the development journey from a 12-week patent attorney study to domain-specific technical tailoring, controlled evaluation, and real-world validation through a closed beta. We demonstrate how expert-identified requirements informed system design and how technical performance was evaluated against established baselines. Finally, we examine the agent's practical utility through real-world use and feedback from patent practitioners.

\vfill

{\scriptsize\color{lggray}
  \noindent
  \techlead\,Tech Lead \quad
  \lableader\,Lab Leader \quad
  \teamlead\,Team Lead\\[-0.0em]
  \noindent
  Authors are listed alphabetically by last name.\par
}

\vspace*{-1.5em}

\end{titlepage}

\pagestyle{lgai}

\tableofcontents
\clearpage
\listoffigures
\listoftables
\clearpage

\section{Introduction}
Across professional fields such as law, science, engineering, and public administration, practitioners rely on search to curate verifiable evidence for complex, high-stakes tasks.
Delivering such high-fidelity search in professional domains presents unique technical challenges that go beyond semantic similarity --- requiring intelligent systems that can comprehend complex domain knowledge, enforce multiple search constraints, and retrieve results that satisfy expert-defined criteria.
Patent practice is a particularly demanding domain that highlights the need for high-fidelity search agents, given its search-intensive workflows and stringent precision requirements~\cite{epo,joho,setchi}.
This report presents how we developed a high-fidelity patent search agent by addressing core technical challenges while tailoring its design and evaluation to the practical needs of corporate IP teams and patent attorneys. To ground system development in real-world needs, we conducted a 12-week Expert Study with patent attorneys, analyzing their search workflows, identifying limitations of existing tools, and deriving system design goals and performance requirements for a high-fidelity search agent.
The report shows how practical problems and their corresponding technical challenges informed the design goals  (Sections~\ref{sec:problem} and~\ref{sec:dg}), which in turn shaped the system design (Section~\ref{sec:system}) and guided its technical and real-world evaluations  (Sections~\ref{sec:techeval} and~\ref{sec:realworld}).

\section{Problem}\label{sec:problem}
Prior-art search is a foundational pillar of patent practice, underpinning core workflows such as assessing whether an invention is novel and non-obvious before filing, finding references to invalidate claims when challenging a patent, and identifying patents that pose infringement risks before product launch.
Across these tasks, a central operation is to retrieve relevant technical disclosures and determine whether they support individual claim elements. Yet useful search requires more than retrieving semantically similar documents. It must fit the practitioners' requirements for precise judgments, iterative exploration, verifiable evidence, confidentiality, and timely results, and deliver outputs in structured, reusable forms rather than remain confined to conversational interfaces. In this section, we first identify these practice problems from an expert study (Section~\ref{sec:up}), then translate them into technical challenges for developing an AI agent for patent search (Section~\ref{sec:tc}).

\subsection{Practice Problems from the Expert Study}\label{sec:up}
In a 12-week study, patent attorneys used AI-assisted search and analysis tools on their own cases. Eight recurring requirements emerged. First, practitioners needed consistent judgments that remained faithful to the original claim wording (PP1), supported by evidence they could inspect and verify (PP4). Existing tools sometimes produced inconsistent correspondence judgments or omitted the passages needed to check them. Second, relevant prior art often used terminology different from the target claims (PP2), requiring search across multiple technical perspectives. Search sessions also evolved as attorneys examined intermediate results, revised conditions, and focused on claim elements not yet covered (PP3). Third, confidential case information could not be sent to external, third-party services and had to remain within the organization (PP5), yet multi-step agentic search still needed to return results quickly enough to support an interactive workflow (PP6). Fourth, practitioners expected search sessions to incorporate their own case documents, including invention disclosures, prosecution histories, and earlier reports, rather than rely on an isolated query (PP7). Finally, search findings had to be compiled into structured work products---such as curated reference lists and claim charts---that practitioners could refine, rather than remaining scattered across chat responses (PP8).

Table~\ref{tab:up_tc} summarizes these requirements and the corresponding technical challenges. Each PP--TC pair shares a number; Appendix~\ref{app:up} provides the underlying observations, examples, and available practitioner quotations.

\begin{table}[!h]
\centering
\caption{Practice problems and corresponding technical challenges}
\label{tab:up_tc}
\small
\begin{tabularx}{\columnwidth}{@{}YY@{}}
\toprule
Practice Problem & Technical Challenge \\
\midrule
\textbf{PP1.} Search judgments must be consistent and faithful to the claim wording & \textbf{TC1.} Precise multi-constraint satisfaction beyond semantic similarity \\
\textbf{PP2.} Search must find relevant prior art across different terminology and expressions & \textbf{TC2.} Bridging domain knowledge and vocabulary gaps \\
\textbf{PP3.} Search must adapt to evolving requirements and intermediate findings & \textbf{TC3.} Tracking and updating constraints across turns \\
\textbf{PP4.} Every search judgment must be verifiable against source evidence & \textbf{TC4.} Evidence-grounded judgments aligned with expert practice \\
\textbf{PP5.} Confidential materials must remain within the organization & \textbf{TC5.} Reliable long-horizon search with a small in-house model \\
\textbf{PP6.} Agentic search must complete within a reasonable time & \textbf{TC6.} Latency-constrained long-horizon search \\
\textbf{PP7.} Search must be grounded in the practitioner's own documents & \textbf{TC7.} Secure document parsing and context grounding \\
\textbf{PP8.} Search results must become structured, reusable work products & \textbf{TC8.} Translating expert workflows into structured human--agent interaction \\
\bottomrule
\end{tabularx}
\end{table}

\subsection{Technical Challenges}\label{sec:tc}

For each practice problem in Table~\ref{tab:up_tc}, we explain what makes it difficult for a patent search agent to address.

\textbf{TC1. Precise multi-constraint satisfaction beyond semantic similarity.} Patent search combines hard bibliographic requirements (such as dates, jurisdictions, applicants, and classifications) with technical judgments on whether a reference discloses specific claim elements and technical features. A semantically similar document may still violate a hard exclusion or fail to disclose an essential element. Even a single eligibility error, for example accepting a reference published after the relevant cutoff date, can undermine a search report. The agent must enforce applicable constraints and evaluate correspondence against the original claim wording rather than an oversimplified paraphrase (PP1).

\textbf{TC2. Bridging domain knowledge and vocabulary gaps.} The same technical concept may be expressed differently across claims, patent specifications, related industries, and practitioner queries. Effective search therefore requires more than keyword matching or generic semantic similarity. The agent must generate and explore alternative technical formulations, drawing on technical domain knowledge and the tradecraft of intellectual property while preserving the invention's defining features (PP2).

\textbf{TC3. Tracking and updating constraints across turns.} Patent search unfolds through successive rounds of broadening, narrowing, and redirecting the search based on intermediate evidence. Practitioners also maintain a candidate pool and revisit claim elements that remain unsupported. The agent must preserve relevant context, distinguish active constraints from those that have been revised or removed, and carry forward previously identified candidates without treating each turn as a new, independent search (PP3).

\textbf{TC4. Evidence-grounded judgments aligned with expert practice.} A plausible search result is not necessarily a verifiable one. Practitioners must be able to inspect the specific source passages supporting each correspondence or eligibility judgment. The agent must therefore anchor every judgment in attributable evidence and judge each condition by the criteria experts apply (PP4).

\textbf{TC5. Reliable long-horizon search with a small in-house model.} For patent attorneys in practice, data confidentiality is imperative. A search system should therefore be self-hosted within the organization's infrastructure (e.g., on-premises) to keep confidential materials internal. This constrains model deployment, as typical in-house compute clusters cannot sustain compute-heavy components such as trillion-parameter LLMs. Yet patent search involves a sequence of query decomposition, candidate retrieval, document reading, evidence comparison, and constraint verification. Sustaining reliable decisions across these steps is difficult for smaller locally deployed models, which may have less reasoning capacity than larger externally hosted alternatives. The challenge is to maintain search quality within the available in-house model and compute budget (PP5).

\textbf{TC6. Latency-constrained long-horizon search.} Agentic search, by design, improves search proficiency at the expense of latency. Compared to one-step retrieval, which returns a ranked list of documents for the original query, an LLM-based search agent searches, inspects, verifies, and iterates the process, which can significantly increase the end-to-end response time. Such long waits may interrupt the iterative workflow of a practitioner, in which they receive and review intermediate results from each search before refining their next search request. To reduce response time, the search agent must limit unnecessary retrieval, reading, and verification while preserving search coverage and judgment accuracy, and the serving system must accelerate both retrieval and LLM inference so that the entire process completes within interactive time limits (PP6).

\textbf{TC7. Secure document parsing and context grounding.} A practitioner's search begins with case-specific materials, including invention disclosures, claim sets, prosecution histories, and earlier reports. These files can be long, scanned, or structurally complex. The system must parse them accurately within the organization's security boundary, extract relevant technical and procedural context, and ensure that this context actually informs subsequent search planning and judgments. Merely extracting document contents is insufficient if the information does not affect the search (PP7).

\textbf{TC8. Translating expert workflows into structured human--agent interaction.} Conversational interfaces allow practitioners to express search intent flexibly, but free-text responses alone do not match how patent search results are reviewed and delivered. Practitioners work with curated references, claim-element coverage, supporting paragraphs, and structured outputs such as claim charts and search reports. The challenge is to translate these expert workflows into a persistent workspace where agent-generated findings can be organized, inspected, edited, and confirmed across turns. The interaction must preserve conversational flexibility while making consequential case decisions, such as adding references to the evidence pool or selecting a primary reference, explicitly subject to practitioner control (PP8).

\section{Design Goals}\label{sec:dg}
Based on the practice problems and technical challenges identified in Section~\ref{sec:problem}, we derive eight design goals (Table~\ref{tab:dg}) for a patent search agent that supports practitioners' real-world workflows. Each goal addresses a corresponding challenge, translating the findings from the expert study into concrete requirements for system design. We state each goal together with the measures by which Sections~\ref{sec:techeval} and~\ref{sec:realworld} evaluate it.

\begin{table}[!h]
\centering
\caption{Design goals and evaluation measures}
\label{tab:dg}
\small
\begin{tabularx}{\columnwidth}{@{}L{0.24\columnwidth}YL{0.27\columnwidth}@{}}
\toprule
Design Goal & Description & Evaluation measures \\
\midrule
\textbf{DG1.} Precise constraint satisfaction & Ensure search results satisfy applicable constraints and correspondence judgments remain faithful to the original claim wording. & CompletePass@10, Coverage@10; Condition Accuracy, Full-Match Hit Rate@5 \\
\midrule
\textbf{DG2.} Domain-aware search & Identify relevant prior art across different terminology, technical domains, and search perspectives. &
Recall@10, Trajectory Recall \\
\midrule
\textbf{DG3.} Adaptive multi-turn search & Track and update search constraints and candidate references as requirements evolve across turns. & Constraint Set Recall and Precision; Negation Accuracy \\
\midrule
\textbf{DG4.} Verifiable search judgments & Provide source-grounded evidence that allows practitioners to verify each judgment against their criteria. & Paragraph-linked judgments; Condition Accuracy; practitioner feedback on evidence \\
\midrule
\textbf{DG5.} Secure in-house deployment & Support reliable long-horizon search using models deployable within organizational security boundaries. &
Recall@10, Trajectory Recall; Full-Match Hit Rate@5 \\
\midrule
\textbf{DG6.} Latency-constrained search & Complete multi-step agentic searches within time constraints suitable for iterative workflows. & Retrieval latency, throughput; end-to-end response time; task accuracy preservation \\
\midrule
\textbf{DG7.} Document-grounded search & Securely process practitioner-provided documents and incorporate their content into search decisions. & Parsing accuracy (MPDocBench); Paper-Attached Search benchmark \\
\midrule
\textbf{DG8.} Expert-grounded, work-product-centered interaction & Translate expert workflows into structured, practitioner-controlled work products through an iterative design process. & Practitioner-controlled selection; beta feedback addressed \\
\bottomrule
\end{tabularx}
\end{table}

\begin{figure}[!htbp]
\centering
\includegraphics[width=0.95\columnwidth]{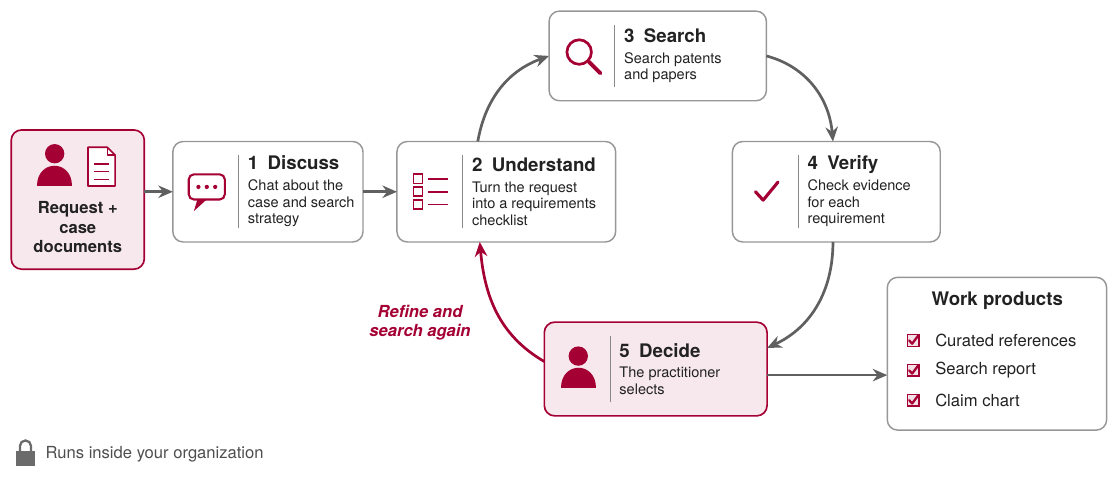}
\caption[Atlas-Patent workflow overview]{Atlas-Patent workflow overview. The practitioner and the agent discuss the case, and the agent then searches and verifies evidence for each requirement. The practitioner decides which references to keep, and can refine the requirements and search again.}
\label{fig:workflow}
\end{figure}

Figure~\ref{fig:workflow} shows, from the practitioner's point of view, the workflow that these goals are meant to support. The practitioner first discusses the case and the search strategy with the agent, and the agent turns the request into a checklist of requirements. The agent then searches patents and papers and checks the evidence for each requirement, and the practitioner decides which references to keep. The cycle repeats until the references are sufficient. It ends in work products: curated references, a search report, and a claim chart.

\FloatBarrier
\section{Atlas-Patent}\label{sec:system}
This section describes how we build Atlas-Patent to support the practitioner workflow in Figure~\ref{fig:workflow} and address the design goals in Section~\ref{sec:dg}. Table~\ref{tab:components} maps each component to the design goals it implements and to the sections that evaluate it.

\begin{figure}[!h]
\centering
\includegraphics[width=\columnwidth]{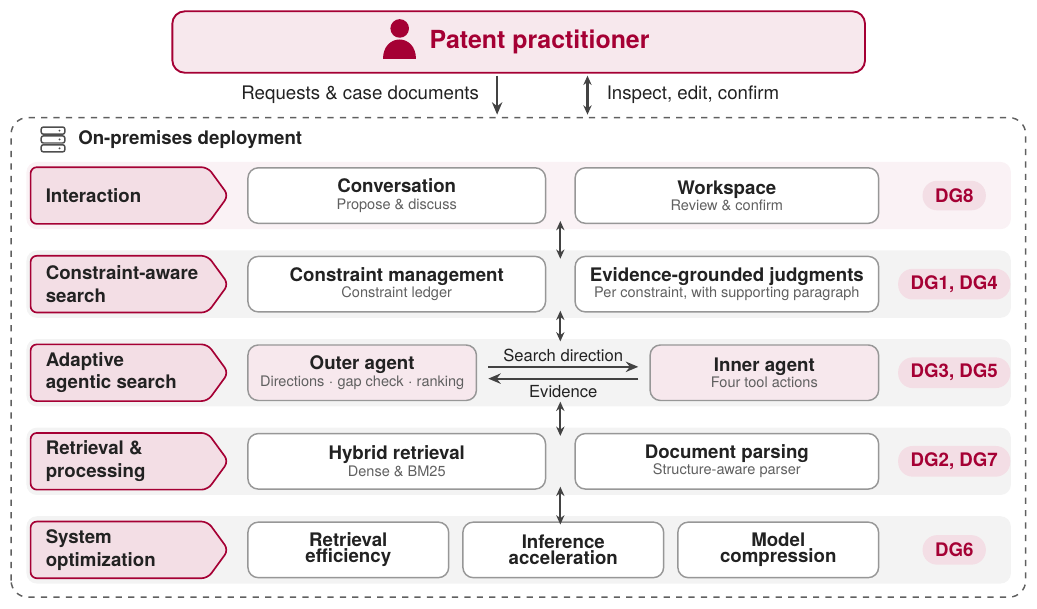}
\caption[Atlas-Patent system overview]{Atlas-Patent system overview. Each layer corresponds to a component described in Section~\ref{sec:system}, and the labels on the right give its primary design goals. The dashed line marks the on-premises deployment boundary.}
\label{fig:arch}
\end{figure}

Figure~\ref{fig:arch} gives an overview of Atlas-Patent as five layers, all deployed within the organization's security boundary. The practitioner works through the interaction layer, where the conversation proposes and the workspace commits changes to the case (Section~\ref{sec:interface}). Below it, the constraint management harness maintains the constraint ledger, and every returned patent carries a per-constraint judgment with its supporting paragraph (Section~\ref{sec:constraint}). In the agentic search layer, an Outer agent selects search directions, checks which constraints still lack evidence, and ranks the final documents, while an Inner agent runs each search episode through four tool actions (Section~\ref{sec:agentic}). Both agents search a hybrid dense--BM25 index over patents and papers (Section~\ref{sec:retrieval}), and a structure-aware parser turns source documents into structured text (Section~\ref{sec:docproc}). The bottom layer reduces the latency of retrieval and LLM inference (Section~\ref{sec:optim}). The labels on the right of the figure give the primary design goals of each layer.

The following subsections describe each component in Table~\ref{tab:components}, from constraint management and evidence-grounded judgment to the practitioner interface.

\begin{table}[!h]
\centering
\caption{System components, design goals, and evaluation}
\label{tab:components}
\small
\begin{tabularx}{\columnwidth}{@{}Ycl@{}}
\toprule
Component & Design goals & Evaluated in \\
\midrule
\ref{sec:constraint} Constraint-Aware \& Evidence-Grounded Search & DG1, DG4 & \ref{sec:eval_constraint}, \ref{sec:expert} \\
\ref{sec:retrieval} Domain-Aware Retrieval & DG2 & \ref{sec:eval_retrieval} \\
\ref{sec:agentic} Adaptive Agentic Search & DG3, DG5 & \ref{sec:eval_retrieval}, \ref{sec:expert} \\
\ref{sec:optim} System Optimization & DG6 & \ref{sec:eval_system} \\
\ref{sec:docproc} Document Processing \& Grounding & DG7 & \ref{sec:eval_constraint}, \ref{sec:eval_system} \\
\ref{sec:interface} Interface \& Interaction & DG8 & \ref{sec:refine}, \ref{sec:effect} \\
\bottomrule
\end{tabularx}
\end{table}

\subsection{Constraint-Aware \& Evidence-Grounded Search}\label{sec:constraint}

When a practitioner changes a requirement, the next search must use the updated set, and each reported match must be traceable to its source. Atlas-Patent supports this through a constraint ledger and paragraph-linked judgments.

\textbf{Constraint management harness.}
Users can begin a search with an underspecified request and articulate further requirements after seeing interim results or answering clarification questions~\cite{xiaohongshu2026vibesearch,tao2026discobench,li2026paperpilot}.
A constraint management harness orchestrates the interaction between the user and the search agent across turns. The harness maintains a \emph{constraint ledger}, in which each entry is a single constraint marked active or inactive. At each turn, the harness adds, revises, or deactivates entries based on the user's instructions. It passes the full set of active constraints to the search agent in the request for that turn. The search agent uses this set to formulate constraints for retrieval and tracks which of those search constraints still lack supporting evidence, as described in Section~\ref{sec:agentic}.

\textbf{Evidence-grounded constraint judgment.}
PANORAMA's paragraph-identification task selects an examiner-cited paragraph from candidates in a cited reference, with the whole claim as the unit of evaluation~\cite{lim2025panorama}. FiNE-Patents links individual claim features to passages in a supplied prior-art document~\cite{knappich2026novel}. Its evaluation uses a fixed claim and a single reference, with binary disclosure judgments for each feature.
For each candidate patent, Atlas-Patent judges whether each active constraint is disclosed ($\bigcirc$), partially disclosed ($\triangle$), or not disclosed ($\times$) in the patent text. A partial match means that the patent discloses only some of the required features. If disclosure is unclear from the patent text, the judgment remains unresolved. For each full or partial match, Atlas-Patent records the source patent and cites the paragraphs that disclose the relevant features.

\subsection{Domain-Aware Retrieval}\label{sec:retrieval}

The retrieval layer indexes patents and papers at the document and paragraph levels. It uses bibliographic metadata to apply date filters and combines a domain-specialized dense retriever with BM25 to match technical concepts and terms.

\textbf{Structured corpus.} Patent search depends on structured information as well as technical text: relevance, eligibility, and deduplication can depend on bibliographic metadata and relationships that semantic similarity alone cannot recover.
We build a corpus of 7.8 million USPTO patents and 1.8 million arXiv computer-science papers, indexed at both document and paragraph levels. Each record retains its title, abstract, claims, description paragraphs, and bibliographic metadata such as filing dates. The corpus also represents links between scholarly papers and patents, citation relationships, patent families, and application-to-grant relationships.
Because an application and its granted patent represent the same underlying patent, we group those records into one search result to avoid duplicate hits while preserving links to the source records. This structure supports retrieval over complete documents and focused passages while keeping related sources connected.

\textbf{Date-aware filtering.} Search intent often includes a date interval. This is especially consequential in patent invalidity analysis, where a reference's timing relative to the applicable critical date can affect its eligibility as prior art. We retain date metadata, including filing dates, and expose it to the retrieval layer so that candidates can be filtered against the interval specified for a search, rather than relying on semantic ranking or post hoc review alone.

\textbf{Dense retriever training.} To bridge vocabulary gaps within this corpus, we trained a domain-specialized dense retriever with contrastive learning, a standard approach for dual-encoder retrieval~\cite{dpr}.
Negative selection is central to this training: random negatives may be too easy, whereas hard negatives are technically similar but irrelevant, requiring the model to distinguish near-matches from relevant disclosures~\cite{xiong2021ance,huang2025dense}.
We therefore mined hard negatives to strengthen this signal.
We also increased the number of negatives used during training, which raises GPU memory demand~\cite{dallanoce2026jurifindit}.
Recent encoder training work combines sequence packing with unpadding to handle variable-length inputs efficiently~\cite{warner2025modernbert}.
Example packing let us fit larger negative sets into each batch. GPU memory utilization exceeded 95\% during training.

\textbf{Hybrid retrieval.}
Dense retrieval can match conceptually related disclosures despite vocabulary differences, while BM25 scores lexical term matches~\cite{chikkamath2026rethinking}. We combine these complementary signals in a hybrid retriever, which outperforms either component alone in our experiments. The fusion function and its parameters can materially affect hybrid ranking quality~\cite{bruch}. We adapt autoresearch~\cite{autoresearch}, the experiment--evaluate--retain loop, to automatically explore and optimize the dense--BM25 configuration for our corpus instead of relying on a manually fixed fusion rule. The resulting retriever combines semantic matching with lexical precision.

\subsection{Adaptive Agentic Search}\label{sec:agentic}

We organize adaptive agentic search into two roles, namely, the Outer agent and the Inner agent, adapting a nested search design in which evidence checks guide follow-up search~\cite{lu2026arex}.

\begin{figure}[!htbp]
\centering
\includegraphics[width=\columnwidth]{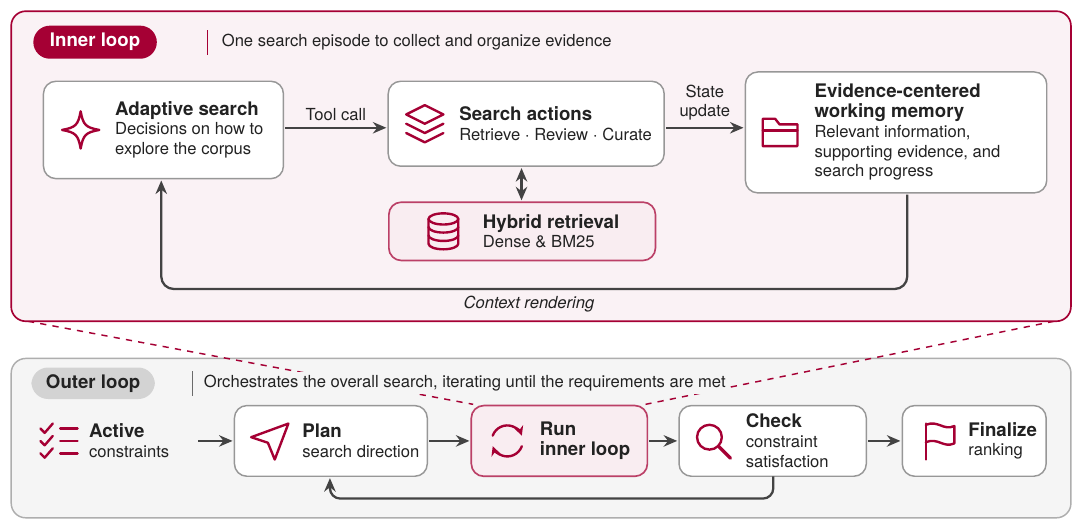}
\caption[Outer and inner search loops]{Outer and inner search loops. Starting from the active constraints, the outer loop, run by the Outer agent, plans a search direction, runs an inner loop, checks constraint satisfaction, and repeats until the constraints are met. In each inner loop, the Inner agent decides how to explore the corpus, calls search actions over the hybrid index, and updates the evidence-centered working memory, which is rendered back as its next input.}
\label{fig:nested}
\end{figure}

\textbf{Hierarchical search.}
The Outer agent takes the request from the constraint management harness (Section~\ref{sec:constraint}) and decomposes or refines its technical constraints into forms suitable for retrieval. It uses these search constraints to select a search direction and ranks the final documents when the search concludes. The Inner agent executes each search episode by retrieving documents, inspecting paragraphs, and retaining evidence linked to individual constraints. After each episode, the Outer agent checks which constraints are supported by the returned evidence and which still lack support. It uses those gaps to decide whether to explore another search direction or conclude. Role-specific prompts allow both roles to share one language model.
Figure~\ref{fig:nested} shows the two roles and how they connect.

\textbf{Evidence-centered working memory.}
At each step, the Inner agent receives a compact state containing candidate documents, retrieved paragraphs, curated evidence, and recent search history. The harness rebuilds this input after each action within configurable size limits. Across episodes, curated evidence is reused for unchanged constraints. Each episode returns an incremental evidence update with supporting passages, which the Outer agent retains in its conversation history to guide subsequent search.

\textbf{Supervised fine-tuning.} The in-house model first learns from a stronger teacher model.
We collect search trajectories that the teacher produces through the same harness.
We filter out invalid actions and train the in-house model on both roles: the Outer agent's planning and ranking, and the Inner agent's tool use.

\textbf{Reinforcement learning.}
We then train the model further on patent-search queries. The model runs its own searches through the same harness used at inference, and it is rewarded for discovering relevant documents, selecting supporting evidence, and ranking the final documents well~\cite{jin2025searchr1}. Invalid actions and redundant searches are penalized. Reference answers are used only to compute the reward.

\subsection{System Optimization}\label{sec:optim}

To reduce end-to-end search latency, we speed up vector-based nearest-neighbor retrieval and accelerate the search agent's inference with search-adapted speculative decoding and FP8 quantization.

\textbf{Retrieval engine.} At the scale of the patent and paper corpus, the dense and lexical indexes must use available RAM, disk bandwidth, and CPU capacity efficiently. We partition the retrieval index into shards, each containing a subset of the documents. A search is executed on the relevant shards, and their local candidates are combined into the final result list~\cite{elasticshards}. This distributes index storage and search work across shard-level indexes. For dense retrieval, we use the Hierarchical Navigable Small World (HNSW) algorithm, a graph-based approximate nearest neighbor method~\cite{hnsw}. We keep the HNSW graph structures resident in RAM so vector search can traverse the graph with minimal disk I/O. In our retrieval-engine measurements, mean latency decreases from 62.4 to 2.27 seconds and p95 latency from 105 to 5.03 seconds, while throughput increases from 1.56 to 29.75 requests per second ($19.1\times$).

\textbf{Speculative decoding.} In long-horizon agentic search workflows, LLM inference accounts for a substantial fraction of end-to-end latency. Here, we reduce the \emph{decoding latency} of the LLM via speculative decoding: a lightweight drafter model proposes multiple candidate tokens, which are then verified by the original target model. After evaluating the latency--throughput trade-offs for multiple drafter architectures, including MTP~\cite{mtp}, EAGLE3~\cite{eagle3}, DFlash~\cite{dflash}, and DSpark~\cite{dspark}, we adopt the DSpark architecture, which exhibits a robust latency-throughput profile across concurrency levels and sequence lengths.
We then train a domain-adapted~\cite{liu2024online} DSpark drafter for our search workflow using a data mixture of search-specific and general-purpose data. Compared to a general-purpose drafter, our search-adapted drafter further reduces latency on search tasks while maintaining comparable speedups on general-purpose tasks. In our evaluation, the trained DSpark drafter reduces measured end-to-end latency from 173.19 to 138.12 seconds relative to a general-purpose MTP drafter.

\textbf{Quantization.} To further reduce the inference latency, we quantize the LLM into lower precision. We opt for FP8 quantization, as it (1) is widely adopted for LLM compression, reporting minimal task accuracy degradation; (2) reduces memory-bandwidth demand, reducing decode latency; and (3) reduces prefill latency via FP8 GEMMs, which are supported on recent AI accelerators. We develop and employ a post-training quantization (PTQ) recipe for our model, which brings a 1.58$\times$ end-to-end speedup over the BF16 model.

\subsection{Document Processing \& Grounding}\label{sec:docproc}

Search over both the corpus and practitioner-supplied documents depends on preserving the structure of the source text. We combine page-level OCR and cross-page reconstruction in a lightweight parser designed for corpus construction and real-time processing.

\textbf{Structured document parser.}
We build a structure-aware parser to construct the structured corpus for Section~\ref{sec:retrieval}. The pipeline first performs page-level OCR on input documents, then aggregates heading candidates across pages and applies post-processing to reconstruct the document's heading hierarchy. It also recovers tables spanning multiple pages and sentences split across page or column boundaries.

\textbf{Lightweight parser engine.}
We design the pipeline using an OCR-specialized VLM ($\leq$1B) and a post-processing VLM ($\leq$4B), enabling both real-time document processing and large-scale database construction. Since page-level OCR is independently executable, it can be parallelized, allowing per-page processing throughput to scale with the available OCR resources. The post-processing VLM is invoked only once per approximately 50 pages on average.

\subsection{Interface \& Interaction}\label{sec:interface}

The interface carries a search from the practitioner's first request to work products such as a claim chart or search report. Practitioners refine the request in conversation and use the workspace to inspect evidence and confirm case decisions.

The interface implements the agent's three fidelity properties (constraint adherence, source-grounded judgment, verifiable evidence) at the point of use and lets the practitioner inspect and correct them. Inspectability is treated as a functional requirement.

\textbf{Governing rule: the conversation proposes, and the workspace commits.} The agent may propose queries, match labels, document selections, and reference combinations. Every case-state change (critical date, evidence-pool membership, label edits) requires an explicit workspace action and generates a corresponding system message in the conversation. Table~\ref{tab:interface-fidelity} maps properties to mechanisms.

\begin{table}[!h]
\centering
\caption{Fidelity properties and interface mechanisms}
\label{tab:interface-fidelity}
\begin{tabularx}{\linewidth}{@{}lXc@{}}
\toprule
Property & Mechanisms & Section \\
\midrule
Constraint adherence & G1 critical-date gate; persistent banner with filter basis; eligibility counts; labeled, toggleable queries & \ref{sec:ui_constraint} \\
\addlinespace
\begin{tabular}[t]{@{}l@{}}Constraint adherence\\(working set)\end{tabular} & Evidence Pool as case state; user-assigned D1; searches kept as separate runs; pool readable by the agent through case tools & \ref{sec:ui_pool} \\
\addlinespace
Source-grounded judgment & Original-text claim panel; editable claim decomposition; labels and Korean descriptions excluded from judgment inputs; graded screening with rationale & \ref{sec:ui_grounded} \\
\addlinespace
Verifiable evidence & Coverage matrix; five-part evidence cell; citation anchors; source warnings; marked user edits; policy-change previews & \ref{sec:ui_evidence} \\
\addlinespace
All (iteration) & L1--L3 loops; repeated-gap warning (L2); combination studio & \ref{sec:ui_loops} \\
\addlinespace
All (output documents) & Purpose chosen at case creation; cell review-status badges; CSV, \texttt{.xlsx}, and \texttt{.docx} export; G5 & \ref{sec:ui_output} \\
\bottomrule
\end{tabularx}
\end{table}

\subsubsection{Workspace Structure}\label{sec:ui_workspace}
\begin{figure*}[!t]
\centering
\includegraphics[width=0.9\textwidth]{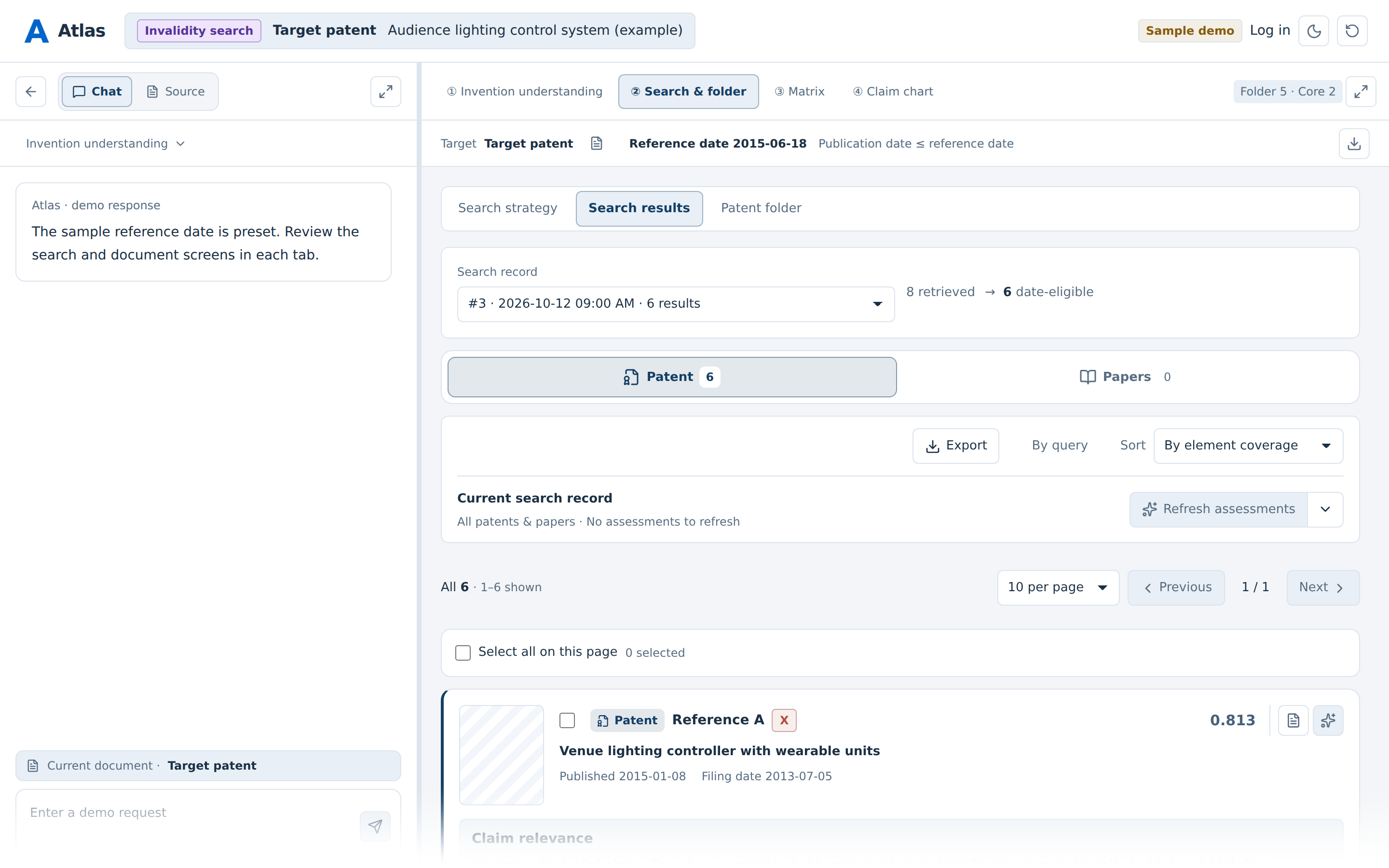}
\caption[Workspace layout]{Workspace layout (invalidity sample case, \emph{Search \& folder} stage). \emph{Left:} conversation pane and the current-document indicator. \emph{Right:} workspace pane with the four-stage navigator (Invention understanding, Search \& folder, Matrix, Claim chart), the persistent case bar (target patent, reference date, and date-filter basis), and the search-results view. All interface screenshots show pre-loaded sample cases in the final beta build. Document names, claim text, and quoted passages are illustrative and do not correspond to actual patent documents.}
\label{fig:ui_workspace}
\end{figure*}

The workspace interface comprises two panes: conversation (left) and workspace (right) (Figure~\ref{fig:ui_workspace}). The width of the conversation pane is adjustable between 30\% and 70\% and is remembered in the browser. Case edits requested in the conversation are saved to the case, confirmed in the conversation, and reflected in the workspace.

\begin{itemize}
    \item \textbf{Conversation output.} Answers are kept short. Actions the practitioner approves return a card that opens the resulting screen, and cited documents open in a source reader beside the conversation.
    \item \textbf{Stage navigator.} Invalidity cases have four stages (invention understanding, search and evidence pool, coverage matrix, and claim chart) and prior-art cases three (invention understanding, search and evidence pool, and search report). Stages are opened by click, and returning to an earlier stage keeps later work.
    \item \textbf{Gates.} In invalidity cases, the coverage-matrix and claim-chart stages remain locked and search execution is refused until the critical date is confirmed (Table~\ref{tab:ui_gates}). Screens whose inputs are missing link to the screen that supplies them. Strategy editing remains available.
    \item \textbf{Data model.} Case (target patent, purpose, critical date) $\rightarrow$ Session (conversation; several per case) $\rightarrow$ Evidence Pool and search history (one per case, shared across sessions) $\rightarrow$ Output document (a claim-chart or report version that records the pool documents it used). The home screen lists cases rather than chat threads.
\end{itemize}

\begin{table}[!h]
\centering
\caption{Workflow gates}
\label{tab:ui_gates}
\begin{tabularx}{\linewidth}{@{}lXX@{}}
\toprule
Gate & Unlock condition & When unmet \\
\midrule
G1 Critical date & Critical date confirmed & Search execution, matrix, and chart blocked; strategy editing allowed \\
G2 Claim elements & $\geq 1$ claim element & Matrix links to the claim elements \\
G3 Pool documents & $\geq 1$ non-excluded document in pool & Matrix and combinations have no documents \\
G4 Purpose & Purpose chosen at case creation & Chart stage only in invalidity cases \\
G5 Export & Open review items acknowledged & Chart version saved with the acknowledged items; export asks for confirmation \\
\bottomrule
\end{tabularx}
\end{table}

\subsubsection{Constraint Adherence}\label{sec:ui_constraint}
\begin{figure*}[!t]
\centering
\includegraphics[width=0.49\textwidth]{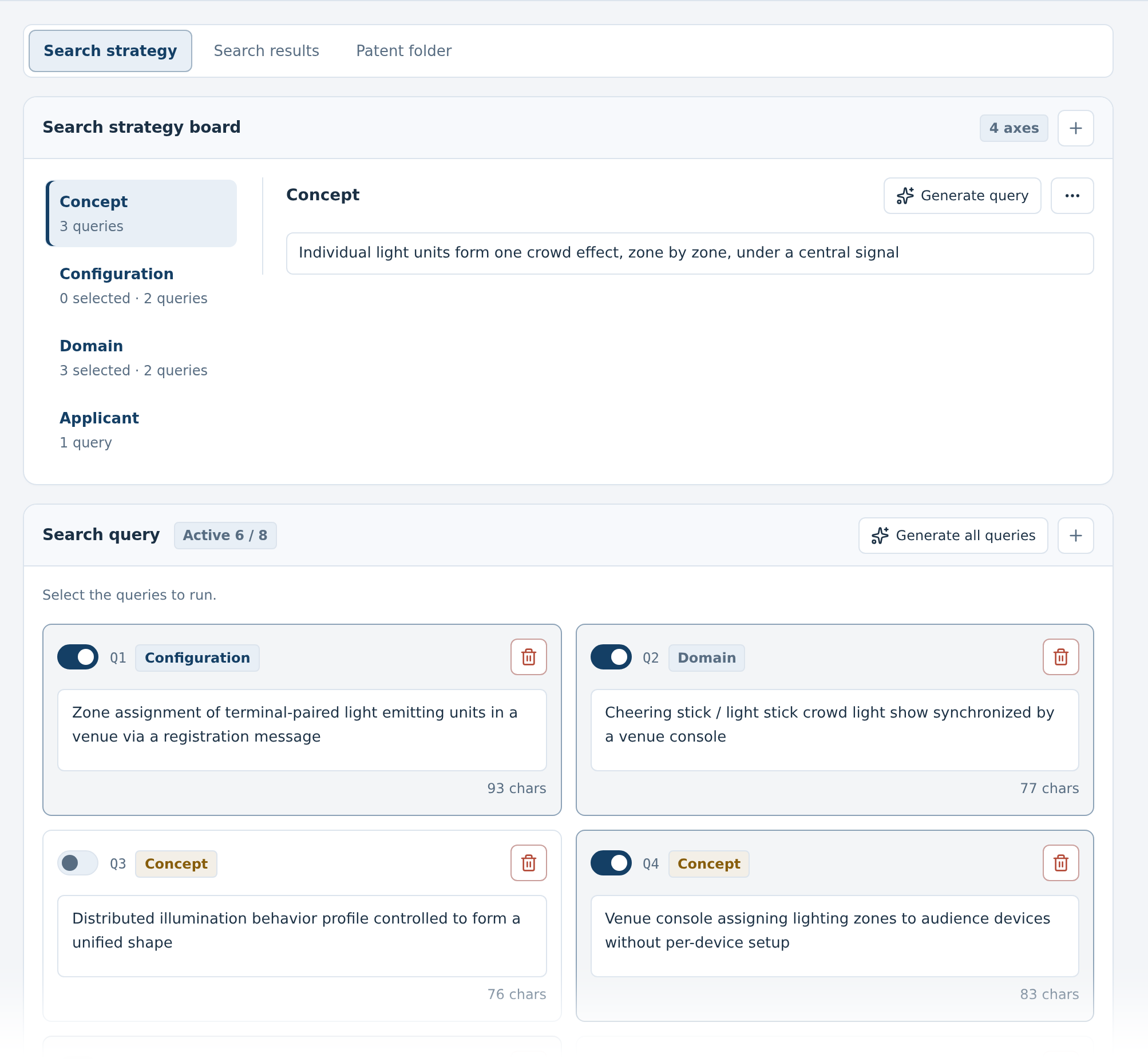}\hfill
\includegraphics[width=0.49\textwidth]{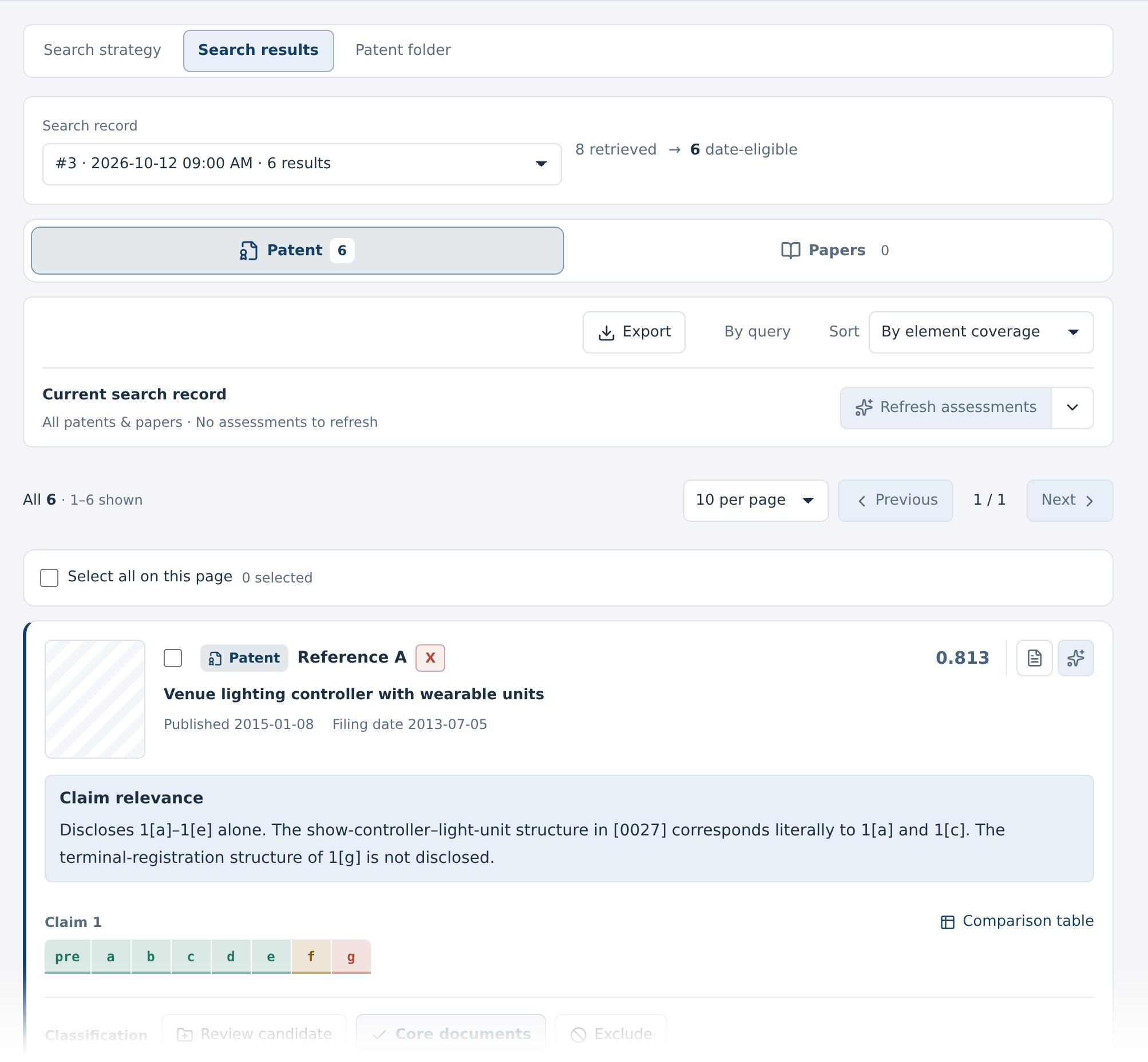}
\caption[Constraint adherence]{Constraint adherence. \emph{Left:} search-strategy board; each generated query is labeled with its search axis and can be toggled individually (6 of 8 active). \emph{Right:} search results with eligibility counts (8 retrieved $\rightarrow$ 6 date-eligible).}
\label{fig:ui_constraint}
\end{figure*}

The central constraint is the critical date, which defines the cutoff after which a document is no longer considered prior art. All active constraints are persistently visible, and no feature may relax a constraint without a visible state change (Figure~\ref{fig:ui_constraint}).
\begin{itemize}
    \item \textbf{Critical-date confirmation (G1).} In invalidity cases, the extracted priority, filing, publication, and grant dates of the target patent are offered as choices, each carrying its metadata source, and the practitioner confirms one as the critical date. Confirmation sets the eligibility filter for the case: documents published on or before the critical date are eligible as prior art. In prior-art cases the critical date defaults to the current day.
    \item \textbf{Critical-date banner.} The banner is pinned across all workspace screens and shows either an unconfirmed critical date, highlighted in color, or the confirmed critical date with its filter basis.
    \item \textbf{Filter status and eligibility counts.} Queries carry no date conditions of their own; the case filter is applied to every query on the server. Result lists report both retrieved and eligible document counts (e.g., ``62 retrieved, 41 eligible''), duplicate entries of the same document are merged, and documents removed by the filters are counted at each step.
    \item \textbf{Search-strategy board.} Search dimensions include concept (generated from the target document and editable), configuration (linked to selected claim elements), domain terminology, and applicant, and users can add their own. Each generated query is labeled with its dimension, editable, and independently toggleable, and only enabled queries are executed. Queries execute in parallel, and failed queries can be retried as a separate run.
\end{itemize}

\subsubsection{Evidence Pool}\label{sec:ui_pool}
\begin{figure*}[!t]
\centering
\includegraphics[width=0.6\textwidth]{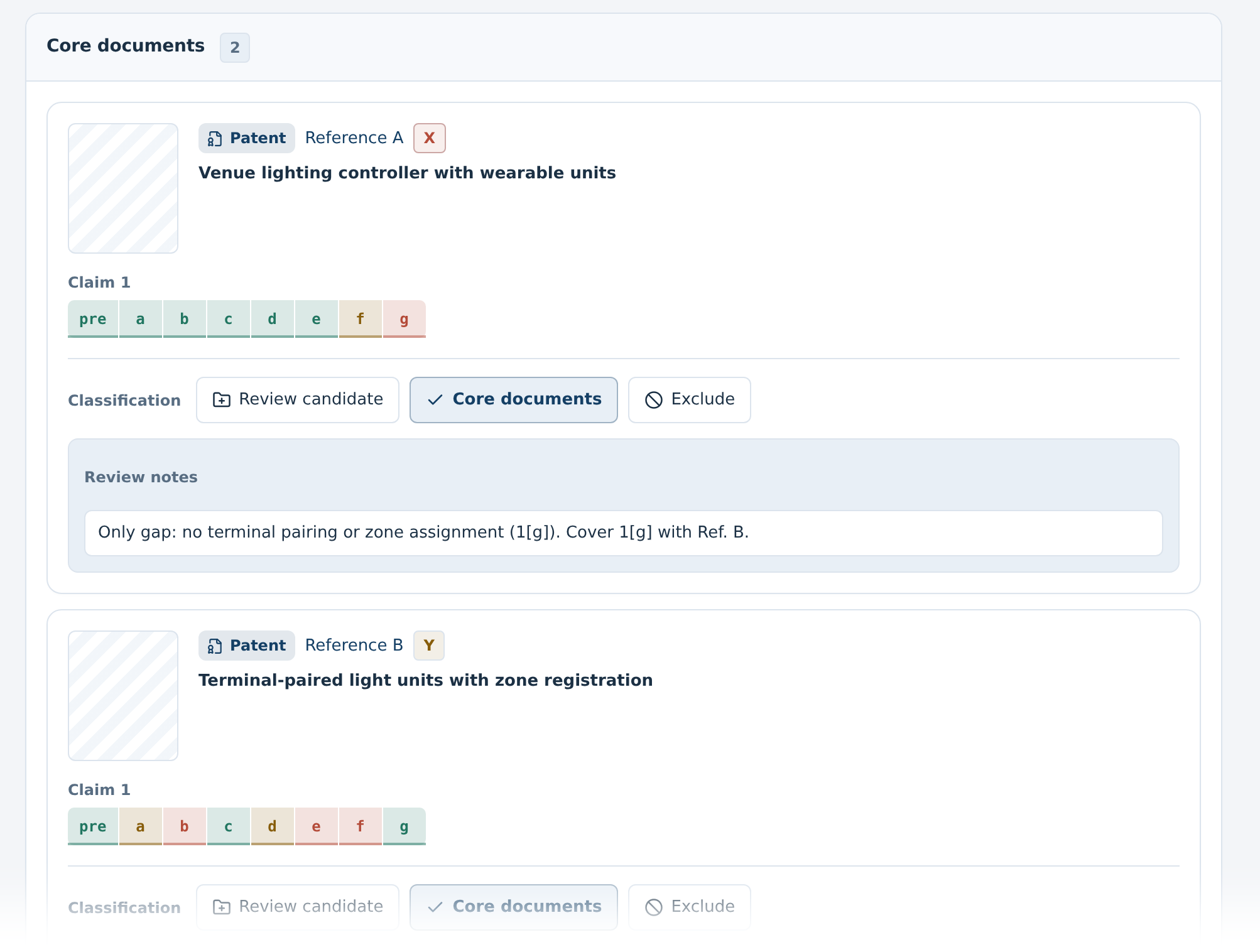}
\caption[Evidence Pool]{Evidence Pool. Core documents are listed with their count. Each core document shows its X/Y/A grade, element-level coverage for claim~1, the three classification controls, and practitioner review notes.}
\label{fig:ui_pool}
\end{figure*}

The Evidence Pool is the user-curated document set and serves as the case state (Figure~\ref{fig:ui_pool}). It is the only working set that persists across turns and sessions. Search results are candidates only.
\begin{itemize}
    \item \textbf{States.} Each document is assigned to one of three categories: candidate, core, or excluded. In each reference combination, the practitioner designates the primary reference (D1), the document that discloses the most claim elements and anchors the argument; the agent does not assign D1.
    \item \textbf{Entry.} Documents enter the pool by selection from search results, individually or in bulk, or by a conversation request that classifies a retrieved document.
    \item \textbf{Persistence.} New searches are kept as separate runs and leave existing classifications unchanged. Pool members are marked in later result lists, and counts are stable across turns and sessions.
    \item \textbf{Agent context.} The agent reads the current pool through case tools when a turn needs it. A diagnosis panel lists claim elements that no pool document covers.
    \item \textbf{Notes and exclusion.} Per-document notes (e.g., ``has X'' or ``lacks Y'') are kept with the pool. Exclusion offers preset reasons and a free-text note and is reversible; notes and exclusion reasons appear in the coverage-matrix export.
    \item \textbf{History.} All additions and removals are logged. Each output document records the pool documents it used.
\end{itemize}

\subsubsection{Source-Grounded Judgment}\label{sec:ui_grounded}
\begin{figure*}[!t]
\centering
\includegraphics[width=0.6\textwidth]{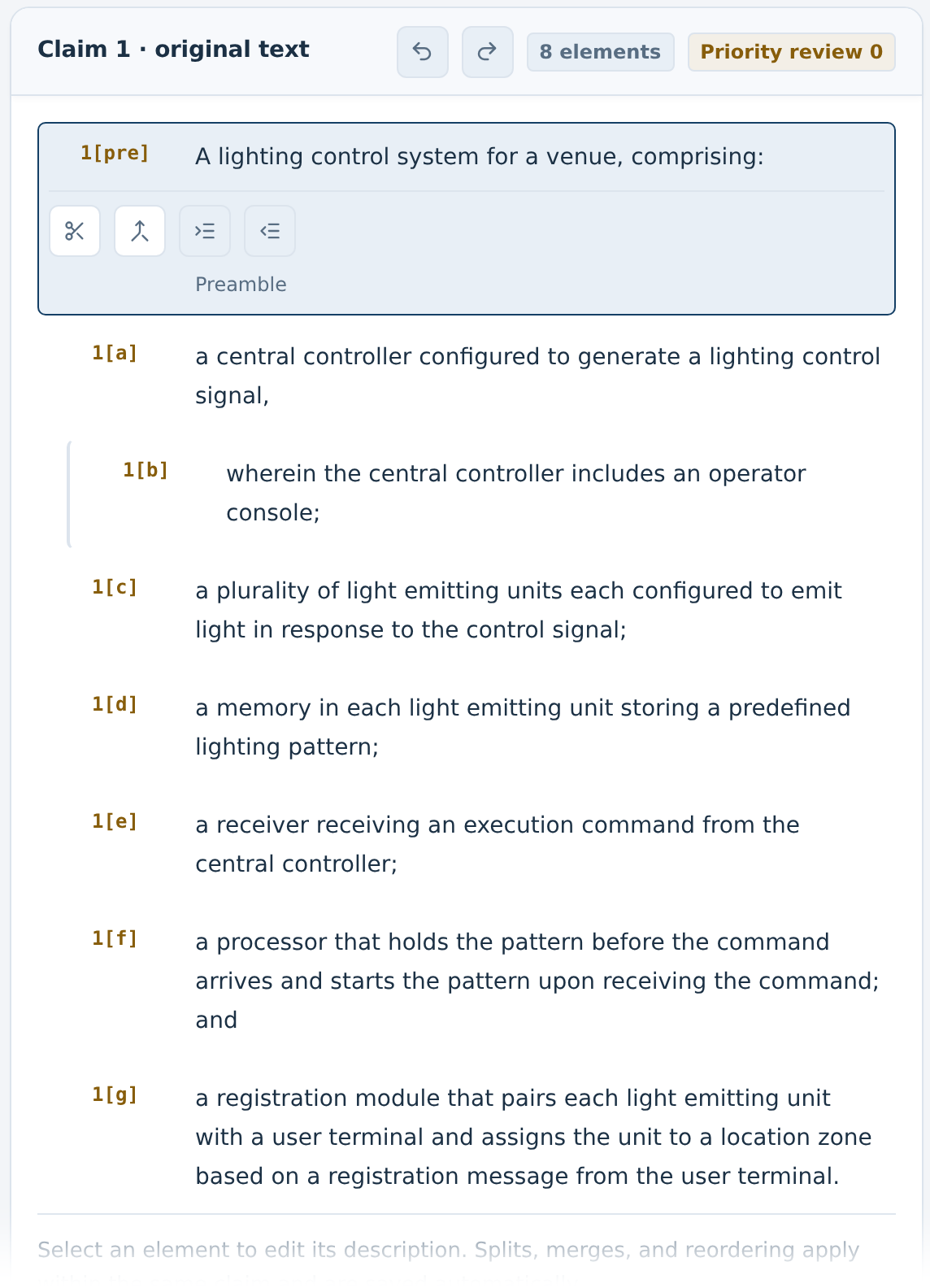}
\caption[Claim panel]{Claim panel (\emph{Claims \& elements}). The claim text is shown with element identifiers (1[pre], 1[a], \ldots) and a nested sub-element (1[b]). Split, merge, and indent controls edit the decomposition.}
\label{fig:ui_claims}
\end{figure*}

Text for reading is separated from text for judgment, and all judgments are based exclusively on the original text (Figure~\ref{fig:ui_claims}).
\begin{itemize}
    \item \textbf{Original-text claim panel.} Claims are displayed in their original wording, divided into elements, with each element identifier set in a monospace typeface at the start of its row. Nested elements are indented under their parent, and identifiers follow reading order (an element nested under 1[b] becomes 1[c]) unless the practitioner assigns a display number. A leading clause that ends in a colon is marked as a preamble candidate for review; in the coverage matrix, preamble rows are collapsed by default and remain included in judgments and counts. Short labels are stored separately from the original text, shown as secondary text, and excluded from the model inputs used for element and combination judgments.
    \item \textbf{Editable claim decomposition.} Claims are initially divided at line breaks or, where there are none, at semicolons and at the colon that ends the preamble. Users can split an element by selecting a position between words, and can merge, indent, or reorder elements. The resulting claim structure defines the rows of both the claim chart and coverage matrix.
    \item \textbf{Typography.} Quotations from source documents are enclosed in quotation marks and set off by a left-side rule or a shaded block. Interface text uses a sans-serif typeface, claim-element identifiers and document numbers use a monospace typeface, and counts and dates use tabular figures.
    \item \textbf{Language.} Interface and explanations are presented in Korean, while claims and prior-art passages remain in English. Korean descriptions of claim elements expand on demand and Judge rationales are shown in Korean translation; neither is used as an input to element judgments.
    \item \textbf{Relevance screening.} In invalidity cases, documents are graded using the practitioner-standard scheme of X (anticipates the claim independently), Y (relevant only in combination with another document), and A (background art), and a numeric score derived from the element judgments accompanies the grade. Grade badges are visually distinct from match labels, because X means the opposite in the two contexts. Each document card is centered on a claim-oriented rationale that maps claim elements to corresponding disclosures rather than on a document summary. Element badges on the card populate the coverage matrix. Results are sorted by the score by default, or by the number of queries that retrieved the document, search-server score, or date, and are paginated 10, 20, or 50 per page. In prior-art cases, each card shows the score, a document summary, and common features and differences with cited passages.
\end{itemize}

\subsubsection{Verifiable Evidence}\label{sec:ui_evidence}
\begin{figure*}[!t]
\centering
\includegraphics[width=0.49\textwidth]{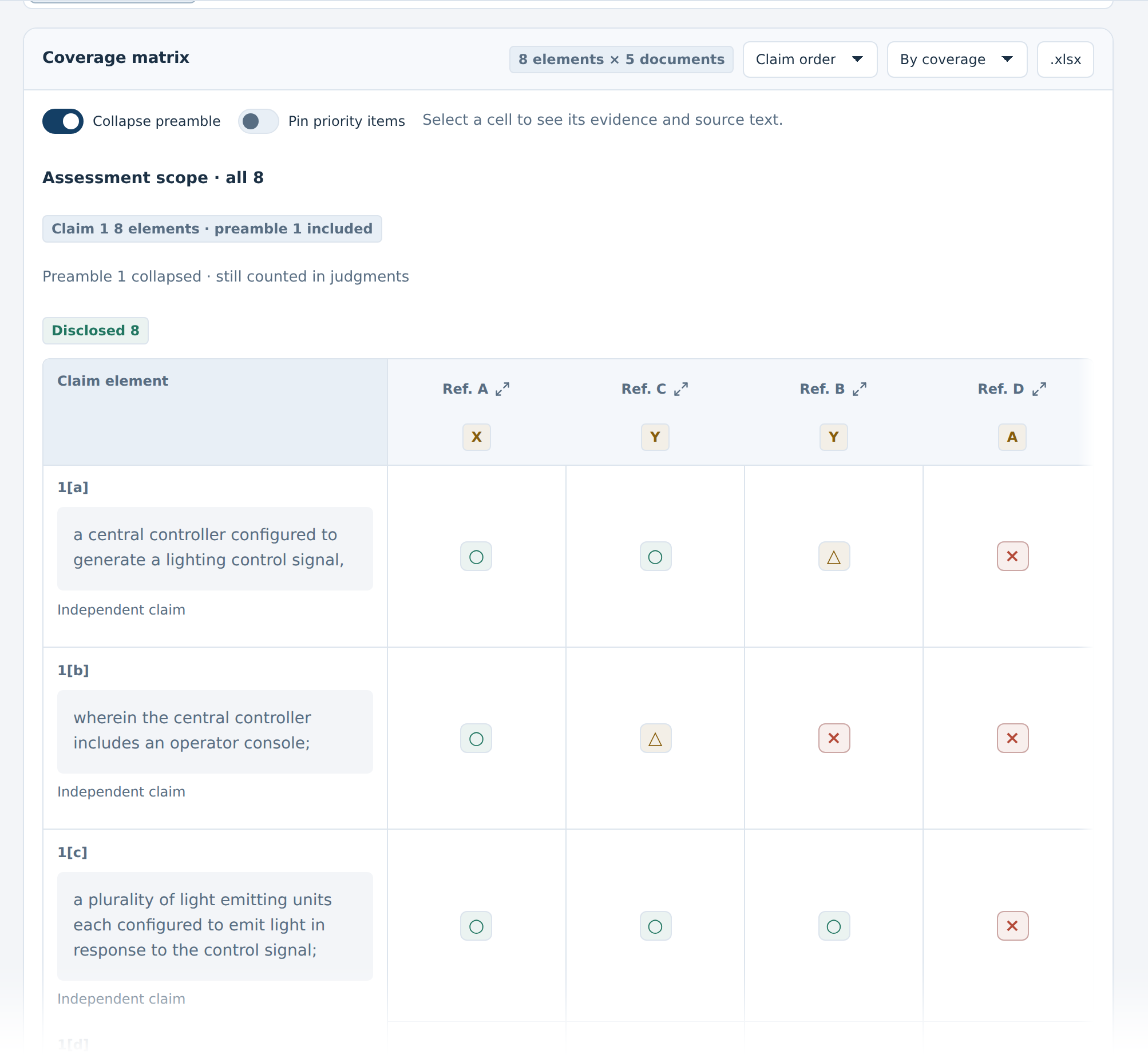}\hfill
\includegraphics[width=0.49\textwidth]{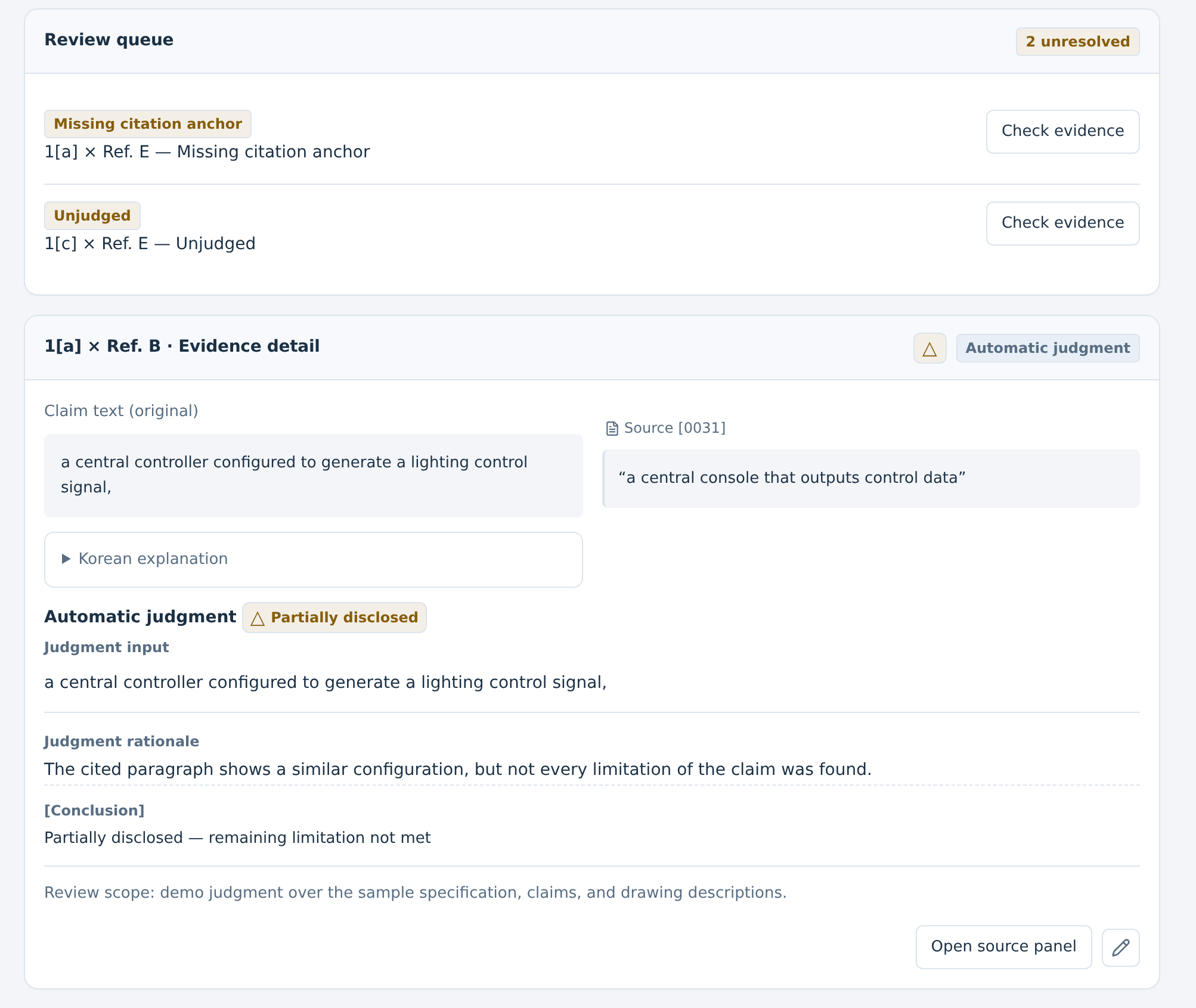}
\caption[Coverage matrix and evidence cell]{Verifiable evidence. \emph{Left:} coverage matrix (8 claim elements $\times$ 5 documents) with $\bigcirc$/$\triangle$/$\times$ match labels and per-document X/Y/A grades. \emph{Right:} expanded evidence cell for 1[a] $\times$ Ref.~B. It shows the claim text next to the quoted source passage with its paragraph number ([0031]), the judgment rationale, the review scope, and a link to the source panel. Judgments that need review are listed in the review queue above.}
\label{fig:ui_evidence}
\end{figure*}

Evidence is inspectable at three levels: matrix, cell, and sentence (Figure~\ref{fig:ui_evidence}).
\begin{itemize}
    \item \textbf{Coverage matrix.} Rows correspond to claim elements, in claim order or with priority elements first, and priority rows can be pinned to the top; preamble rows are collapsed by default. Columns correspond to the documents in the pool that have not been excluded, sorted by coverage or grade. Each cell contains a match label: $\bigcirc$ (disclosed), $\triangle$ (partially disclosed), or $\times$ (not disclosed), distinguished by symbol and color. Reading down a column identifies D1 candidates, while reading across a row reveals disclosure gaps. Unjudged cells show a gray ``?'' label, distinct from $\times$.
    \item \textbf{Evidence cell.} Each matrix cell expands to display (1) the match label; (2) the supporting passages, quoted exactly and labeled with their paragraph number or claims-section position; (3) the Judge rationale in Korean, with [Matches] / [Does not match] / [Conclusion] fields recorded when a practitioner reviews the cell; (4) a link that opens the stored source at the passage and highlights it in context; and (5) the stored source sections the judgment covered. Claim-chart cells also show the query that retrieved the document.
    \item \textbf{Source attribution.} Each judgment stores its supporting passages as citation anchors (paragraph and character range in the cited document). AI-generated combination arguments are marked as inference until a practitioner edits them, conversation answers link to the documents they used, and claim-chart exports give the location of every quoted passage.
    \item \textbf{Source warnings.} An unconfirmed critical date is highlighted in the case banner, and result cards carry a source warning when the source text could not be retrieved or a paper was revised after the critical date.
    \item \textbf{User edits.} In the claim chart, clicking a match label opens the cell editor with the next label in the $\bigcirc \rightarrow \triangle \rightarrow \times$ cycle preselected. A changed label requires a reason. Edited cells are marked with a brass-colored left rule, the earlier AI judgment remains visible beside the practitioner's version, and the cell leaves the review queue once saved as reviewed.
    \item \textbf{Determinism.} Judgments are cached by query and source text, so repeated assessments of the same document reuse the stored result. Changing the purpose or the interpretation mode re-evaluates the affected cells and previews the per-cell changes before they are applied.
\end{itemize}

\subsubsection{Iteration Loops}\label{sec:ui_loops}
\begin{figure}[!htbp]
\centering
\includegraphics[width=0.85\columnwidth]{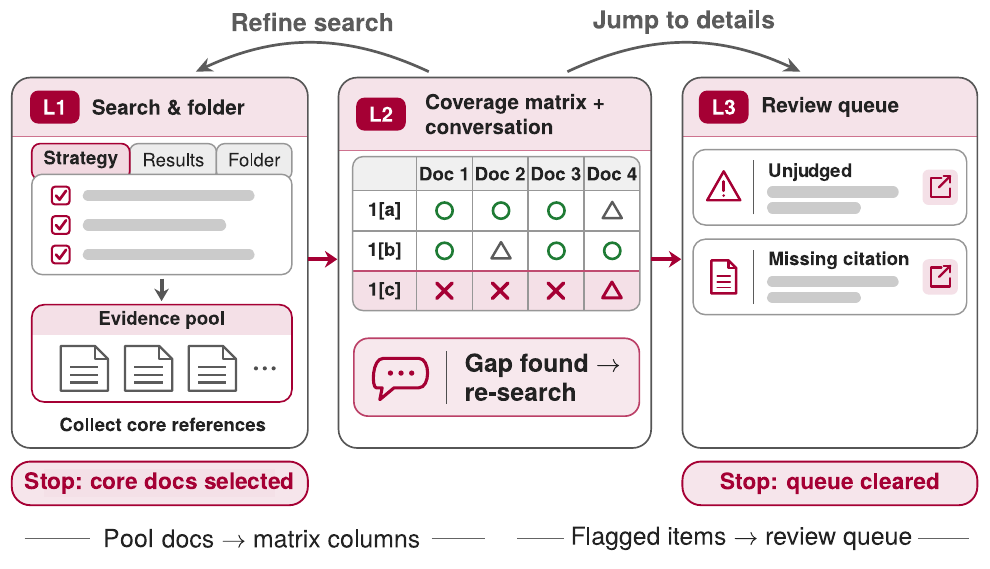}
\caption[Wireframes of the interaction loops]{Interaction loops and stopping criteria, drawn on simplified wireframes of three workspace screens: Search \& folder (L1), Coverage matrix with the conversation (L2), and Review queue (L3). The wireframes are schematic drawings, not screenshots of the interface. Stop badges mark where L1 and L3 end.}
\label{fig:ui-loops}
\end{figure}

\begin{figure*}[!t]
\centering
\includegraphics[width=0.6\textwidth]{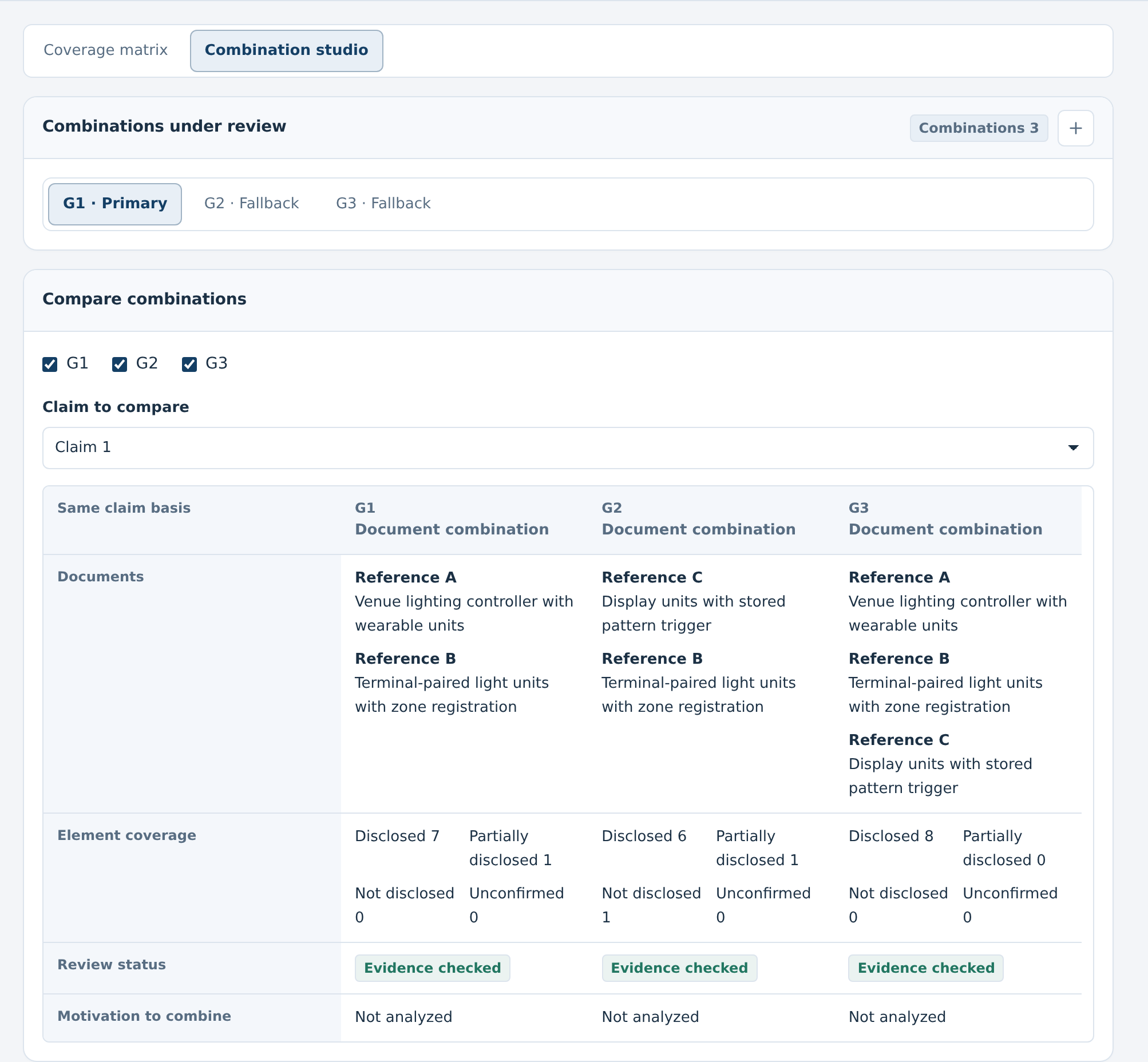}
\caption[Combination studio]{Combination studio. Three combinations (G1 primary; G2 and G3 fallback) are compared on the same claim basis by their documents, element coverage (disclosed, partially disclosed, not disclosed, unconfirmed), review status, and motivation-to-combine analysis.}
\label{fig:ui_combination}
\end{figure*}

Three iterative loops are treated as first-class workflows. Each is confined to a dedicated set of screens (Figure~\ref{fig:ui-loops}).
\begin{itemize}
    \item \textbf{L1 Pool accumulation.} The workflow proceeds from the search-strategy board to parallel query execution, relevance screening, evidence-pool construction, and diagnosis. The loop ends when the practitioner has selected the core documents, and any remaining uncovered claim elements are listed by element ID.
    \item \textbf{L2 Gap-targeted re-search.} The loop is triggered from an element listed below the coverage matrix as uncovered or partially covered, or from an uncovered-element link within a document combination. The agent drafts one to three queries in the conversation panel from (1) the element's claim text and claim context, (2) the element's saved description, (3) passages cited from D1 when a combination is selected, and (4) earlier queries in the case; documents already in the pool are excluded from the results. The user edits and executes the queries. Each re-search is logged with its target element, and a warning appears after three consecutive re-searches fail to improve the element's best match.
    \item \textbf{Combination studio.} Invalidity arguments are constructed from a designated D1 and secondary references, ranked by order as the primary argument (G1) or fallback arguments (Figure~\ref{fig:ui_combination}). While references are selected, each candidate shows its element coverage and which of D1's uncovered elements it would supply; the saved combination shows its per-claim coverage and lists elements still lacking evidence. More than three references trigger a warning, because argument strength decreases as additional references are required. Uncovered elements provide direct links to the gap-targeted re-search workflow (L2).
    \item \textbf{L3 Verification.} Unjudged cells, judgments whose quoted passage could not be located in the source, matches without a supporting passage, judgments based on a partial source, and judgments made under an earlier claim decomposition or interpretation are collected into a single review queue. Each item states what requires review, where it occurs, and why it was flagged, and links directly to its location. The loop terminates when the review queue is empty or all remaining items are explicitly dismissed. Cell edits are logged to track re-verification cost.
\end{itemize}

\subsubsection{Claim Charts, Reports, and Export}\label{sec:ui_output}
\begin{figure*}[!t]
\centering
\includegraphics[width=0.49\textwidth]{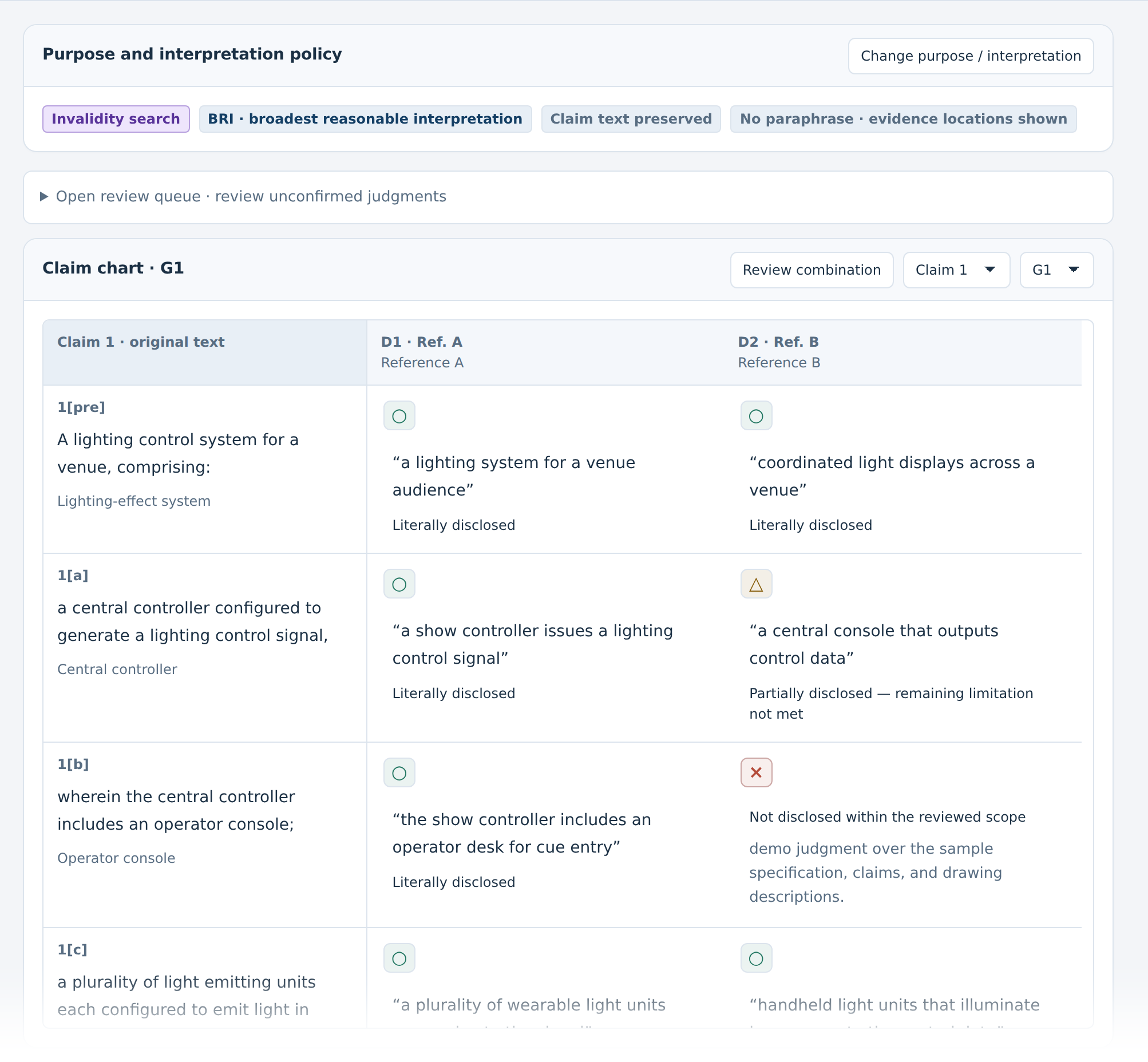}\hfill
\includegraphics[width=0.49\textwidth]{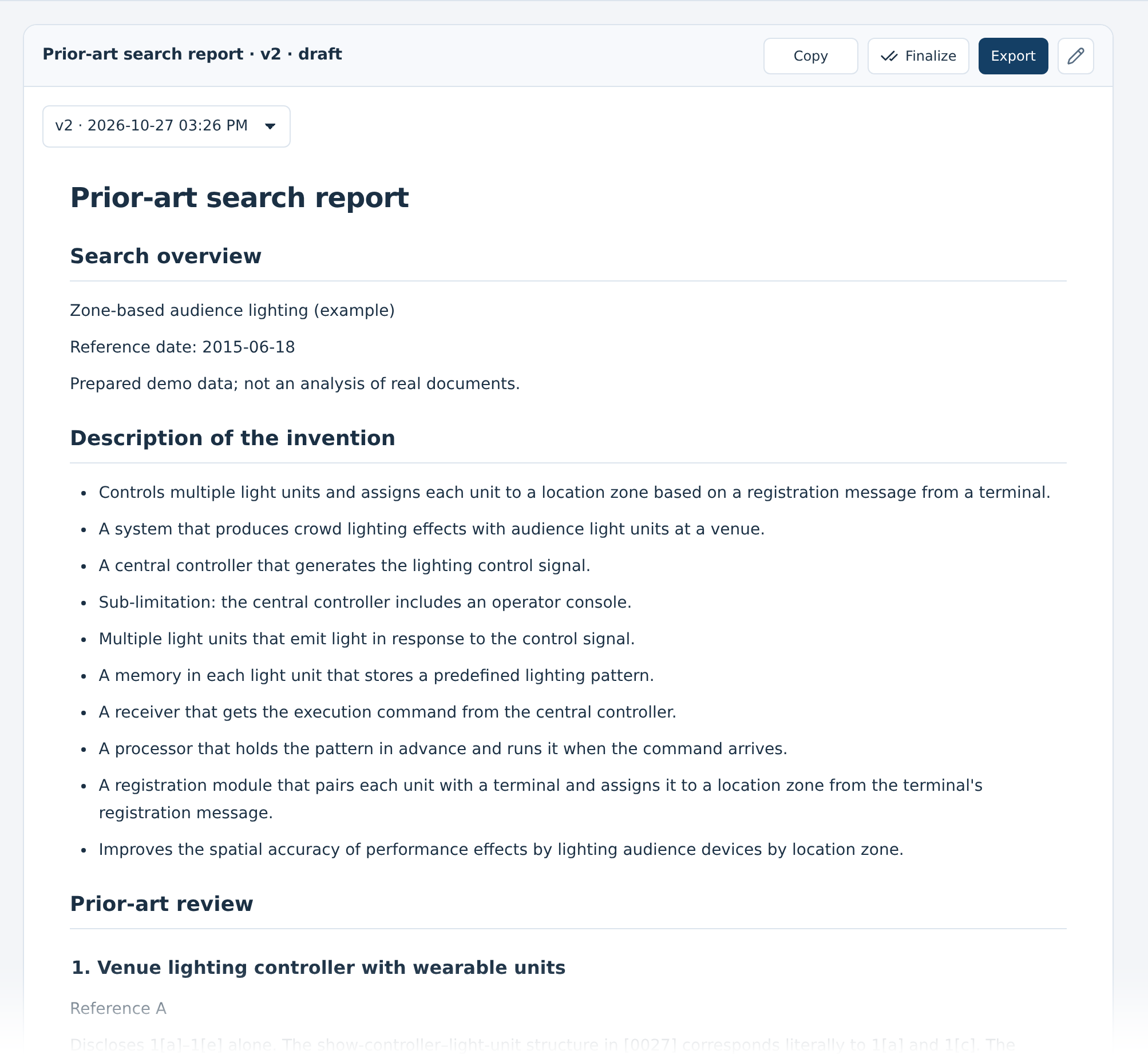}
\caption[Claim chart and search report]{Output documents. \emph{Left:} claim chart editor for combination G1, with the declared purpose and interpretation policy (invalidity search; BRI). The claim text appears against references D1 and D2; each cell holds a match label, the quoted passage, and a judgment note. \emph{Right:} prior-art search report (prior-art sample case) generated from the references the practitioner included.}
\label{fig:ui_output}
\end{figure*}

The matrix and the confirmed combinations are turned into the documents practitioners deliver: a claim chart and a search report (Figure~\ref{fig:ui_output}).
\begin{itemize}
    \item \textbf{Purpose (G4).} The case purpose (invalidity search or prior-art search) is chosen at case creation and determines the workflow and its deliverable: a claim chart for invalidity search and a search report for prior-art search. Changing the purpose or the interpretation mode (broadest reasonable or literal) re-evaluates the judgments and previews a per-cell comparison before it is applied. The purpose is shown in the header on every screen, and the claim-chart screen also shows the interpretation mode.
    \item \textbf{Claim chart editor.} The left column contains the original claim text, while short labels are shown only as secondary text. Cell contents follow the structure described in Section~\ref{sec:ui_evidence}.
    \item \textbf{Search report.} In prior-art cases, the search report contains sections for the invention overview, the references examined, per-reference details, a comparison table, a conclusion, and the review scope; each version is marked as a draft or the final version. The conclusion summarizes common features and differences without legal conclusions, the review-scope section states the reference date, the number of search runs, and the number of references examined, and cited references are those the practitioner included.
    \item \textbf{Export.} Claim charts are exported from saved chart versions as CSV files with columns for claim, element, reference, match label, supporting passage, rationale, and retrieving query; each reference is given as an abbreviated identifier (D1, D2, \ldots) with its publication number. The coverage matrix is exported from the current case state as an \texttt{.xlsx} workbook with the matrix and sheets for the reference legend (each identifier with its publication number and full title), search history, excluded documents with their reasons, a condition snapshot, the folder state, and review status as text. The prior-art search report is exported as \texttt{.docx}. Exports with unresolved review items require explicit confirmation (G5).
\end{itemize}

\FloatBarrier
\section{Technical Evaluation}\label{sec:techeval}
We evaluate Atlas-Patent in two settings. This section assesses technical performance against the design goals under controlled conditions. Section~\ref{sec:realworld} examines how the deployed system fits practitioners' own workflows and how their feedback informed its refinement.

\subsection{Evaluation Setup}\label{sec:evalsetup}
The technical evaluation has two parts. Component-level evaluation (Sections~\ref{sec:eval_retrieval} to~\ref{sec:eval_system}) measures each part of the system on benchmarks, and the expert-based evaluation (Section~\ref{sec:expert}) has patent attorneys judge the search results in blind, controlled experiments.

\textbf{Benchmarks.} Retrieval and agentic search are evaluated on PANORAMA-102 and PANORAMA-103, which are built from patent examination records with \S102 and \S103 rejections, and on Persona-102, which rewrites \S102 cases as practitioner-style search requests. Constraint satisfaction and constraint tracking are evaluated on our workflow benchmark, which contains multi-turn search conversations and conversations that start from an attached paper. Document parsing is evaluated on MPDocBench.

\textbf{Baselines.}
In the retrieval benchmarks, we compare the in-house model at three stages (base, after supervised fine-tuning, and after reinforcement learning) with hybrid retrieval alone and Codex (GPT-5.5), which uses the same document and paragraph retrievers as Atlas-Patent. In the workflow benchmark and expert evaluation, we write Atlas (\emph{model}) for the Atlas-Patent search system paired with a given LLM. The workflow benchmark includes Codex on the Multi-Turn Search set. In the expert evaluation, Atlas (GPT-5.5) denotes the Atlas search harness running GPT-5.5. The expert evaluation also includes commercial services (e.g., Perplexity-Patents and Claude Chats).

\textbf{Metrics.} Retrieval is measured by Recall@10 and Trajectory Recall. Constraint satisfaction is measured by CompletePass@10 and Coverage@10, and constraint tracking by Constraint Set Recall and Precision. The expert evaluation reports Condition Accuracy, Negation Accuracy, and Full-Match Hit Rate@5. System efficiency is measured by latency and throughput. Each metric is defined in the section that reports it.

\subsection{Component-Level Evaluation}

\subsubsection{Retrieval \& Agentic Search Performance (DG2, DG5)}\label{sec:eval_retrieval}
\begin{itemize}
\item \textbf{PANORAMA and Persona-augmented benchmark.} We evaluate patent retrieval on three benchmarks. PANORAMA-102 and PANORAMA-103 each contain 500 queries derived from actual patent examination records involving \S102 and \S103 rejections, respectively. Each query uses the original examined claim text, with the patent documents cited as grounds for rejection serving as relevance labels.

Persona-102 contains 511 synthetic search requests derived from \S102 cases. These requests express selected claim-derived technical requirements through three professional perspectives: a novelty-focused patent examiner using precise, neutral language; a natural-language patent attorney expressing requirements as clear search instructions; and a mechanism-focused patent attorney emphasizing component interactions and operational flows. Queries are written in English or Korean with English technical terminology. This benchmark evaluates retrieval from practitioner-style requests alongside the original claim-text benchmarks.

\item \textbf{Dense--sparse hybrid retrieval performance.} Our hybrid retriever combines BM25 lexical matching with dense semantic retrieval. As a conventional retrieval baseline without agentic exploration, it achieves Recall@10 of 15.0\%, 9.4\%, and 21.1\% on \S102, \S103, and Persona-102, respectively~(Table~\ref{tab:panorama}).

\item \textbf{In-house model vs.\ commercial baselines.}
As shown in Table~\ref{tab:panorama}, starting from
a base model with $<10$B parameters, SFT improves Recall@10 by 6.3--13.7~percentage points across the three benchmarks, and subsequent RL adds another 1.8--3.7~percentage points. The in-house model achieves 26.6\%, 16.0\%, and 36.2\% Recall@10 on \S102, \S103, and Persona-102, exceeding
the Codex baseline by 4.6, 2.6, and 2.2~percentage points, respectively.

Trajectory Recall measures recall over all documents actually discovered during the search, including those omitted from the final ranking. RL further improves this metric over SFT by 4.3, 4.1, and 7.2~percentage points on \S102, \S103, and Persona-102, respectively, reaching 44.8\%, 34.0\%, and 55.2\%. These results exceed
the Codex baseline by 11.3, 11.6, and 15.3~percentage points. Together with the Recall@10 improvements, these gains show that RL strengthens both relevant-document discovery and final retrieval performance. They are consistent with an RL-trained policy that continues productive exploration beyond initially plausible candidates before concluding the search.

\end{itemize}

\begin{table}[!h]
\centering
\caption[PANORAMA results]{PANORAMA results (\%)}
\label{tab:panorama}
\ifdefined\panoramabox\else\newsavebox{\panoramabox}\fi
\sbox{\panoramabox}{%
\begin{tabular}{@{}lcccccc@{}}
\toprule
& \multicolumn{3}{c}{Recall@10} & \multicolumn{3}{c}{Trajectory Recall} \\
\cmidrule(lr){2-4}\cmidrule(l){5-7}
Configuration & \S102 & \S103 & Persona & \S102 & \S103 & Persona \\
\midrule
Hybrid retrieval & 15.0 & 9.4 & 21.1 & - & - & - \\
Codex (GPT-5.5)\textsuperscript{\ensuremath{\dagger}} & 22.0 & 13.4 & 34.0 & 33.5 & 22.4 & 39.9 \\
Base model ($<10$B parameters) & 13.2 & 7.5 & 18.8 & 30.4 & 22.9 & 38.2 \\
+ SFT & 24.8 & 13.8 & 32.5 & 40.5 & 29.9 & 48.0 \\
\rowcolor{lgred!8} + SFT $\rightarrow$ RL (in-house model) & \textbf{26.6} & \textbf{16.0} & \textbf{36.2} & \textbf{44.8} & \textbf{34.0} & \textbf{55.2} \\
\bottomrule
\end{tabular}}
\begin{minipage}{\wd\panoramabox}
\usebox{\panoramabox}\par\vspace{3pt}
{\footnotesize \textsuperscript{\ensuremath{\dagger}} Codex uses the same document and paragraph retrievers as Atlas-Patent.\par}
\end{minipage}
\end{table}

\subsubsection{Constraint Satisfaction \& Evidence Grounding (DG1, DG4, DG7)}\label{sec:eval_constraint}

We evaluate both multi-turn refinement and search with an attached paper by measuring how well Atlas-Patent tracks active constraints and how well its results satisfy them. We first describe the retrieval data used to construct the paper-attached workflow.

\begin{itemize}
\item \textbf{Claim-level retrieval data for paper-attached search.}
Practitioners expect the case materials they provide, including related papers, to inform their prior-art searches (PP7). When a practitioner attaches a paper, the system must identify technical details relevant to the invention and use them to guide the search (TC7). To study this setting, we construct a claim-level prior-art retrieval dataset from 1,813 Pap2Pat paper--patent pairs. For applications with non-final rejection notices (USPTO code \texttt{CTNF}), we select the earliest notice by official date, as in PANORAMA, and identify claims rejected under 35 U.S.C. \S~102 or \S~103. We take the full text of each query from the most recent claim filing before the notice unless the examiner specifies an earlier filing. We record the selected filing date as the search cutoff. Each query is linked to its source patent application and paired paper. The record includes the patent title and abstract, with the full text of any directly referenced parent claims in a separate field. We retain only claims with at least one U.S. patent document cited in support of the rejection and use the cited documents as the retrieval targets. When the notice identifies a reference only by name or label, we resolve it using the same-day citation list (USPTO Form 892), applying OCR when needed. The resulting dataset contains 2,791 queries from 207 paper--patent pairs, with 3,958 query--document links across 409 distinct U.S. patent documents.

\item \textbf{Workflow benchmark construction.} To evaluate constraint-aware search the way practitioners use it, the workflow benchmark covers two workflows: refining a search over multiple turns, and searching from an attached paper. The multi-turn search set is derived from PANORAMA claims and averages 4.7 turns per conversation, and the Paper-Attached Search set is built from the paper--patent pairs described above and averages 9.2 turns per conversation. Each conversation is built from one examined claim, which is decomposed into atomic constraints. A simulated user with a patent-attorney persona then drives the conversation through 13 scenarios: three that open a search (pasting the claim, describing the invention, or following a discussion of the attached paper); six that change it (narrow, broaden, revise, remove, focus, switch); and four that ask about the attached paper (overview, detail) or the retrieved patents (detail, compare). In the Paper-Attached Search set, the persona additionally varies across three levels of technical expertise. Each search turn is annotated with its active constraints and the patents that satisfy all of them, and every conversation is provided in English, Korean, and Korean with English technical terminology.
We compare Atlas-Patent with Codex (GPT-5.5) on the Multi-Turn Search set only.

\item \textbf{Constraint satisfaction.} To evaluate the end-to-end result of each search turn, CompletePass@10 and Coverage@10 are used to measure whether a top-ten patent meets every active constraint and how many of the constraints the top ten cover. Running an in-house model, Atlas-Patent covers more of the active constraints than
the Codex baseline on the multi-turn search set (Coverage@10 96.2\% against 95.8\%), with a CompletePass@10 of 72.5\% (Table~\ref{tab:workflow}). It keeps this level on the Paper-Attached Search set (70.1\% CompletePass@10).

\item \textbf{Constraint tracking.} To evaluate constraint management on its own, Constraint Set (C-Set) Recall and Precision are used to measure whether the constraints the system holds match what the practitioner wants, with none missing and none left over. Atlas-Patent is ahead of
the Codex baseline on the multi-turn search set (C-Set Recall 97.3\% against 93.3\%, C-Set Precision 93.5\% against 84.3\%; Table~\ref{tab:workflow}), and reaches 85.4\% and 77.1\% on the longer Paper-Attached Search conversations.
\end{itemize}

\begin{table}[!h]
\centering
\caption[Workflow benchmark]{Workflow benchmark (\%)}
\label{tab:workflow}
\setlength{\tabcolsep}{3.5pt}
\ifdefined\workflowtablebox\else\newsavebox{\workflowtablebox}\fi
\sbox{\workflowtablebox}{%
\begin{tabular}{@{}lcccc@{}}
\toprule
& \multicolumn{2}{c}{Constraint satisfaction} & \multicolumn{2}{c}{Constraint tracking} \\
\cmidrule(lr){2-3}\cmidrule(l){4-5}
System & CompletePass@10 & Coverage@10 & C-Set Recall & C-Set Precision \\
\midrule
\multicolumn{5}{@{}l}{\textit{Multi-Turn Search}} \\
Codex (GPT-5.5)\textsuperscript{\ensuremath{\dagger}} & \textbf{75.3} & 95.8 & 93.3 & 84.3 \\
Atlas (base model) & 54.2 & 80.2 & \textbf{97.3} & 92.9 \\
\rowcolor{lgred!8}
Atlas (in-house model) & 72.5 & \textbf{96.2} & \textbf{97.3} & \textbf{93.5} \\
\midrule
\multicolumn{5}{@{}l}{\textit{Paper-Attached Search}} \\
Atlas (base model) & 48.2 & 74.4 & 84.8 & \textbf{78.5} \\
\rowcolor{lgred!8}
Atlas (in-house model) & \textbf{70.1} & \textbf{91.0} & \textbf{85.4} & 77.1 \\
\bottomrule
\end{tabular}}
\begin{minipage}{\wd\workflowtablebox}
\usebox{\workflowtablebox}\par\vspace{3pt}
{\footnotesize C-Set: Constraint Set. All scores are averages over search turns in the three language versions.\par}
{\footnotesize \textsuperscript{\ensuremath{\dagger}} Codex uses the same document and paragraph retrievers as Atlas-Patent.\par}
\end{minipage}
\end{table}

\subsubsection{System Efficiency \& Document Parsing (DG6, DG7)}\label{sec:eval_system}
We measure latency from individual retrieval calls through complete searches. We also test whether the document parser recovers the text and structure of multi-page inputs.

\begin{itemize}

\item \textbf{Retrieval latency and throughput.} We compare the original retrieval engine with the optimized engine described in Section~\ref{sec:optim}, which partitions the index across shards and keeps the HNSW graphs in memory for dense retrieval.
Mean latency per retrieval call falls from 62.4 to 2.27 seconds, while p95 latency falls from 105 to 5.03 seconds (Table~\ref{tab:latency}). Thus, 95\% of retrieval calls complete in about five seconds or less, shortening the wait for evidence before the agent can plan its next search step. The optimized engine also handles 29.75 requests per second, up from 1.56, a $19.1\times$ increase in throughput.

\item \textbf{LLM inference acceleration.} We measure the end-to-end search latency per query at different numbers of concurrent requests and report the end-to-end speedup and task accuracy degradation ($\Delta$R@10) across acceleration techniques (Table~\ref{tab:inference_acceleration}). For speculative decoding, we compare four drafter configurations: no drafter, general-purpose MTP, general-purpose DSpark, and our search-aligned DSpark. At 4 concurrent requests, MTP shortens search latency by $1.60\times$ and the search-aligned DSpark drafter by $2.00\times$, a further $1.25\times$ over the general-purpose MTP; at 16 concurrent requests, the speedups are $1.36\times$ and $1.51\times$. The general-purpose DSpark drafter stays close to MTP ($1.63\times$ and $1.34\times$), while the search-aligned DSpark raises the mean acceptance length (AL) from about 3.5 to 5.4 tokens, showing that training the drafter for the search workload further reduces inference time.
We also evaluate FP8 quantization of the target model, with and without the search-aligned drafter. With the same search-aligned drafter attached, quantizing the target model from BF16 to FP8 reduces the mean end-to-end search latency from 138.12 to 112.87 seconds at 4 concurrent requests and from 316.67 to 208.51 seconds at 16. Relative to the baseline (BF16, no drafter), the final configuration (FP8, search-aligned drafter) achieves speedups of $2.45\times$ and $2.30\times$, while Recall@10 stays within one percentage point of the unquantized baseline.

\item \textbf{End-to-end search latency.} Table~\ref{tab:e2e_search_latency} reports the mean end-to-end search latency of Atlas-Patent across model configurations at 4 concurrent requests. Atlas (in-house model) takes 276.85 seconds, already below Atlas (GPT-5.5) at 294.50 seconds. With latency optimizations (search-aligned drafter and quantization), latency falls to 112.87 seconds, $2.45\times$ faster than the unoptimized in-house model and $2.61\times$ faster than Atlas (GPT-5.5). This is within the roughly three minutes that practitioners said they could wait (Appendix~\ref{app:up}, PP6), with all execution kept in-house.
\item \textbf{Document parsing accuracy.} We evaluate our parser on MPDocBench~\cite{mpdocbench}, a recent open document parsing benchmark that assesses not only OCR fidelity at the individual-page level but also the ability to accurately reconstruct section hierarchies across multiple pages. Our parser substantially outperforms the baselines considered in our evaluation on MPDocBench. Notably, among the evaluated metrics, table of contents (ToC) extraction benefits the most from the introduction of a VLM-based post-processing step. Furthermore, on our internal Korean-language PDF parsing benchmark, curated from domain-specific documents and validated by end users, our parser achieves a score of 93, substantially outperforming two widely used PDF parsing tools, PyMuPDF~\cite{pymupdf} and PyMuPDF4LLM~\cite{pymupdf4llm}, which score 64 and 83, respectively.
\end{itemize}

\begin{table}[!h]
\centering
\caption{Retrieval engine latency and throughput}
\label{tab:latency}
\begin{tabular}{@{}lccc@{}}
\toprule
& Before & After & Change \\
\midrule
Mean latency (s) & 62.4 & 2.27 & $-96\%$ \\
p95 latency (s) & 105 & 5.03 & $-95\%$ \\
Throughput (req/s) & 1.56 & 29.75 & $19.1\times$ \\
\bottomrule
\end{tabular}
\end{table}

\begin{table*}[!h]
\centering
\caption{Impact of speculative decoding and quantization}
\label{tab:inference_acceleration}
\setlength{\tabcolsep}{4pt}
\resizebox{\textwidth}{!}{%
\begin{tabular}{@{}ll*{2}{rrrr}@{}}
\toprule
\multirow{2}{*}{Precision} & \multirow{2}{*}{Drafter}
& \multicolumn{4}{c}{$c=4$}
& \multicolumn{4}{c}{$c=16$} \\
\cmidrule(lr){3-6} \cmidrule(lr){7-10}
& & $\Delta$R@10 & AL & E2E (s) & Speedup
  & $\Delta$R@10 & AL & E2E (s) & Speedup \\
\midrule
\multirow{4}{*}{BF16}
& None                     & 0.00    & --   & 276.85 & $1.00\times$
                           & 0.00    & --   & 479.45 & $1.00\times$ \\
& MTP (general-purpose)    & 0.00    & 3.53 & 173.19 & $1.60\times$
                           & $+0.33$ & 3.53 & 352.32 & $1.36\times$ \\
& DSpark (general-purpose) & $+0.67$ & 3.56 & 169.63 & $1.63\times$
                           & $+3.00$ & 3.56 & 358.85 & $1.34\times$ \\
& DSpark (search-aligned)    & $+2.00$ & 5.41 & 138.12 & $2.00\times$
                           & $+1.00$ & 5.40 & 316.67 & $1.51\times$ \\
\midrule
\multirow{2}{*}{FP8}
& None                     & $+1.34$ & --   & 175.50 & $1.58\times$
                           & $+2.33$ & --   & 283.68 & $1.69\times$ \\
& DSpark (search-aligned)    & $-1.00$ & 5.49 & 112.87 & $2.45\times$
                           & $+1.00$ & 5.45 & 208.51 & $2.30\times$ \\
\bottomrule
\end{tabular}%
}
\end{table*}

\begin{table}[!h]
\centering
\caption{End-to-end search latency of Atlas-Patent across model and inference configurations}
\label{tab:e2e_search_latency}
\begin{tabular}{@{}lr@{}}
\toprule
Model configuration & Latency (s) \\
\midrule
Atlas (GPT-5.5)                 & 294.50 \\
Atlas (In-house model)                & 276.85 \\
Atlas (In-house model, optimized) &  112.87 \\
\bottomrule
\end{tabular}
\end{table}

\subsection{Expert-Based Controlled Evaluation (DG1, DG3, DG4, DG5)}\label{sec:expert}
To complement the benchmark scores, we ask patent attorneys to judge whether the top search results meet the stated conditions in controlled tasks drawn from practice.

We confirm that Atlas-Patent outperforms a commercial patent search service on evaluation tasks curated from patent practice. During development, we evaluate the Atlas search harness with three patent attorneys in blind, controlled experiments across three settings built from two task sets. Settings~1 and~2 evaluate the first turn of the first and the second task set, and Setting~3 evaluates the follow-up turns of the second task set. Atlas-Patent denotes Atlas (in-house model), the Atlas search harness running our in-house model.
We evaluate Atlas (GPT-5.5) as a reference configuration. The evaluation also includes Perplexity-Patents and, in Setting~1, Claude Chats. We evaluate Perplexity-Patents using a paid Pro subscription with the default model setting, Best (Auto). We evaluate Claude Chats through its web-based chat interface using a paid Pro subscription, retaining the preconfigured model and effort settings (Claude Opus 5.5, High). Tables~\ref{tab:expert} and~\ref{tab:expert_multi} give the results.

\textbf{Single-turn search.} In the first turn of each task, the Atlas search harness is ahead of the commercial services in both single-turn settings (Table~\ref{tab:expert}).
In Setting~1, Atlas (GPT-5.5) is the only Atlas configuration evaluated. It returns at least one reference that satisfies every search condition for 77.8\% of the queries, against 55.6\% for Perplexity-Patents and 33.3\% for Claude Chats. In Setting~2,
Atlas (in-house model) does so for 88.9\% of the queries, against 77.8\% for Perplexity-Patents, and its Condition Accuracy is 86.7\%, which is 12.6 percentage points higher.
It also matches Atlas (GPT-5.5) on Full-Match Hit Rate@5 while running a model that can be deployed in-house.

\textbf{Multi-turn search.} In Setting~3, which covers the second and third turns, where conditions are added and excluded, Atlas (in-house model) is ahead of the commercial service on every metric (Table~\ref{tab:expert_multi}). Its Full-Match Hit Rate@5 is 55.6\% against 44.4\%, and its Negation Accuracy is 65.0\% against 55.6\%, which shows that it follows excluded conditions more reliably.
Atlas (in-house model) keeps its lead in the third turn as well; the gap in Full-Match Hit Rate@5 is 11.1~percentage points in both the second and the third turn.

\begin{table}[!h]
\centering
\caption[Expert evaluation: single-turn search performance]{Expert evaluation: single-turn search performance (\%)}
\label{tab:expert}
\ifdefined\experttablebox\else\newsavebox{\experttablebox}\fi
\sbox{\experttablebox}{%
\begin{tabular}{@{}llcc@{}}
\toprule
Setting & System & Condition Acc.\ & Full-Match Hit@5 \\
\midrule
Setting 1 & Commercial search (Perplexity-Patents) & 65.0 & 55.6 \\
 & Commercial assistant (Claude Chats) & 63.6 & 33.3 \\
 &
Atlas (GPT-5.5) & \textbf{80.1} & \textbf{77.8} \\
\midrule
Setting 2 & Commercial search (Perplexity-Patents) & 74.1 & 77.8 \\
 &
Atlas (GPT-5.5) & \textbf{91.1} & \textbf{88.9} \\
\rowcolor{lgred!8} &
Atlas (in-house model) & 86.7 & \textbf{88.9} \\
\bottomrule
\end{tabular}}
\begin{minipage}{\wd\experttablebox}
\usebox{\experttablebox}\par\vspace{3pt}
{\footnotesize Target patents and the number of conditions differ between Settings 1 and 2, so scores are comparable only within a setting.\par}
\end{minipage}
\end{table}

\begin{table}[!h]
\centering
\caption[Expert evaluation: multi-turn search performance]{Expert evaluation: multi-turn search performance (\%)}
\label{tab:expert_multi}
\begin{tabular}{@{}llccc@{}}
\toprule
Setting & System & Condition Acc.\ & Negation Acc.\ & Full-Match Hit@5 \\
\midrule
Setting 3 & Commercial search (Perplexity-Patents) & 76.0 & 55.6 & 44.4 \\
\rowcolor{lgred!8} &
Atlas (in-house model) & \textbf{79.8} & \textbf{65.0} & \textbf{55.6} \\
\bottomrule
\end{tabular}
\end{table}

\textbf{Task construction.} The experimental tasks are drawn from seven weeks of close collaboration with the three attorneys on tasks from their patent practice, and we run them blind and controlled: every system receives the same queries, and the attorneys judge the results without knowing which system returned them. Each task is a three-turn invalidity search against a patent claim, in which search conditions taken from the claim elements are added and excluded from turn to turn. For each task set, each attorney judges three tasks (27 queries per system) and marks every condition as met or not met for the top five results.

\textbf{Metrics.} Condition Accuracy is the share of conditions on which a result agrees with the query (kept conditions met, excluded conditions not met), averaged over the top five results. Negation Accuracy restricts this to excluded conditions. Full-Match Hit Rate@5 is the share of queries with at least one result that agrees on every condition. %

\section{Real-World Evaluation}\label{sec:realworld}
Section~\ref{sec:techeval} measures technical performance through benchmarks and blind expert comparisons. To assess how Atlas-Patent fits day-to-day patent practice, we ran a closed beta in which practitioners used the system on their own cases. Their feedback shows where the system helped them find and verify prior art, where the workflow needed improvement, and how we refined the workspace in response.

\subsection{Closed-Beta Study Setup}
\subsubsection{Participants \& Study Procedure}
We recruited 16 patent professionals, including patent analysts and attorneys, from five patent law firms and conducted a three-week closed beta (29 October to 17 November 2026). Participants used the system in their patent practice, particularly for pre-filing patentability and invalidity assessments. They provided feedback on the UI/UX and functionality, and we incorporated it into daily iterative updates throughout the closed beta.

\subsubsection{Feedback Collection}\label{sec:feedback}
This section relies on the feedback that participants reported and on the changes we made in response. Feedback was recorded as tickets. Each ticket describes an observation or a request in the participant's own words, often with a proposed improvement, and we recorded how each one was addressed. Between 29 October and 17 November 2026, participants filed 64 tickets: 35 improvement suggestions, 20 issue reports, and 9 feature requests. We resolved 47 of them during the closed-beta period, including 18 of the 20 issue reports.

\subsection{Expert-Grounded Interface Refinement (DG8)}\label{sec:refine}
The interface was derived from the practice problems of the 12-week expert study (Section~\ref{sec:problem}) and realized as the structured workspace of Section~\ref{sec:interface}. There, the conversation proposes and the workspace (Evidence Pool, Coverage Matrix, claim chart, and report) holds the decisions the practitioner confirms. The closed-beta turned this design into a fast refinement loop. Between 29 October and 16 November, we merged 43 pull requests and redeployed the system seven times. Most changes made the agent more transparent and controllable, rather than adding new functions:
\begin{itemize}
  \item \textbf{Verifiable judgments (14 changes).} The judge's output is shown in the Coverage Matrix, evidence keeps its paragraph location, and preamble judgments are restricted to the preamble's own wording.
  \item \textbf{Constraint handling (12 changes).} Filter state is shown explicitly, claim components survive edits and AND/OR splits, and reference dates are suggested from USPTO metadata.
  \item \textbf{Work products (11 changes).} These add search-result export, explicit report finalization, and bulk categorization in the Evidence Pool.
\end{itemize}
For example, practitioners can now add their own core component, bound to a quoted source passage, directly in search preparation. The query is then marked for regeneration.

Nearly all of these refinements came directly from practitioner feedback: 40 of the 43 pull requests above answered a specific ticket, and three examples show how that feedback translated into changes:
\begin{itemize}
  \item \textbf{Original wording in the Coverage Matrix.} The matrix first listed claim elements as short Korean paraphrases. A practitioner reported that, to decide whether a reference supports an invalidity ground, they would still have to prepare a separate document that sets the claim wording against the reference text. The matrix now shows each claim element in its original wording next to the quoted passage of each reference, with a link to its location in the source.
  \item \textbf{Not disclosed versus not yet verified.} A practitioner asked that a cell still awaiting evidence be distinguished from a confirmed ``not disclosed''. Unverified cells now have their own mark, and the review queue lists only the document and cell checks that need the practitioner's attention.
  \item \textbf{Faster curation.} Practitioners asked to classify several references at once. Results can now be selected and classified in bulk, and common exclusion reasons are offered as choices.
\end{itemize}
Changes like these reached participants within days of the request.

\subsection{Real-World Effectiveness \& Usability}\label{sec:effect}
Participants reported value in three areas.
\begin{itemize}
  \item \textbf{Finding prior art (DG2).} In one invalidity case, a participant reported that the search returned the references they had already identified with other tools, together with a further reference they had not found before and considered worth reviewing. In the participant's words (translated from Korean): ``The search itself paid off.''
  \item \textbf{Seeing how results were produced (DG1, DG4).} Participants valued seeing how the result list narrowed at each filtering step, and the search queries that the agent generated along separate axes such as concept, configuration, effect, and field of application.
  \item \textbf{Structured comparison (DG4, DG8).} Participants described as useful the element-by-element comparison of a target claim with each reference, the link from each judgment to the place where the reference discloses it, and the claim chart that sets the reference text against each claim element. They also valued the combination analysis, which separates technical field, problem, consistency, and the patentee's likely counterarguments.
\end{itemize}
Participants also shaped how the agent presents its work. They asked for original wording instead of paraphrases, exact source locations, clearer judgment states, and direct control over what is searched and assessed. These requests match the fidelity properties that Atlas-Patent is built on, and Section~\ref{sec:refine} shows how we answered them during the beta.

\subsection{Findings}\label{sec:findings}
The closed-beta study yields three key findings:
\begin{itemize}
  \item \textbf{The search finds useful prior art.} Participants confirmed references they already knew and found new ones (DG2).
  \item \textbf{Practitioners want to see and control the agent's reasoning.} Most requests concerned original wording, source locations, judgment states, and control over the search, which are the properties the system was designed around (DG4, DG8).
  \item \textbf{A short feedback loop works.} We resolved 47 of the 64 tickets during the beta period, and changes reached participants within days.
\end{itemize}

\section{Conclusion}\label{sec:conclusion}
We presented \textbf{Atlas-Patent}, a high-fidelity search agent developed from a 12-week study with patent attorneys and validated through benchmark, blind expert, and closed-beta evaluations. By co-designing domain-specialized hybrid retrieval, an in-house search model trained with SFT and RL, latency optimizations, on-premises document parsing, and an inspectable, work-product-centered workspace, Atlas-Patent shows that a locally deployable model can outperform the evaluated commercial search service on constraint-driven prior-art search. Atlas-Patent (in-house model) achieves higher recall than Codex (GPT-5.5) on the retrieval benchmarks. It matches Atlas (GPT-5.5) on Full-Match Hit Rate@5 in Setting~2 of the expert evaluation. Our experience underscores that high-fidelity search in professional practice is not a model- or retrieval-only problem, but requires end-to-end alignment across constraint enforcement, source-grounded verification, response latency, and practitioner control. The design principles and evaluation methodology established here transfer directly to high-fidelity search across other demanding domains, including law, science, engineering, and public administration.

\clearpage
\appendices
\section{Practice Problems in Detail}\label{app:up}
The study involved three patent attorneys with complementary professional backgrounds (Table~\ref{tab:participants}). Across their cases, the attorneys used five AI search and analysis tools. The study materials comprise 18 interviews, four written usage logs, and 23 work products, including search reports and claim charts.

\begin{table}[!h]
\centering
\caption{Expert study participants}
\label{tab:participants}
\small
\begin{tabularx}{\columnwidth}{@{}lL{0.3\columnwidth}Y@{}}
\toprule
Participant & Experience and fields & Main work \\
\midrule
Attorney A & 10 years; IT and AI & Patent drafting \\
Attorney B & 15 years; AI and robotics & Filing, risk review, and patent landscaping \\
Attorney C & 14 years; healthcare and IoT & Prior-art search, landscaping, and invalidity and litigation work \\
\bottomrule
\end{tabularx}
\end{table}

\textbf{PP1. Search judgments must be consistent and faithful to the claim wording.} Whether a reference discloses a claim element must be judged against the original claim language. The tools' assessments were sometimes inconsistent: within a single run, one tool assigned the same reference scores of 94\% and 67\%, while repeating another analysis changed a score from 89\% to 44\%. Summarizing claim elements into short labels also introduced errors when those labels replaced the original language as judgment criteria. In one case, a tool assessed an element as undisclosed even though an examiner had found the same reference to anticipate it.

\textbf{PP2. Search must find relevant prior art across different terminology and expressions.} Practitioners search across several perspectives, including the underlying concept, technical configuration, specialized terminology, and competitor applicants. Automatically generated queries sometimes copied claim wording too literally or generalized it into unfamiliar terms. Both approaches risked excluding relevant references described using alternative expressions.

\textbf{PP3. Search must adapt to evolving requirements and intermediate findings.} In the invalidity-search workflow described by participants, practitioners often begin with a primary reference, identify claim elements it does not cover, and search for additional supporting references. They repeat this process as evidence accumulates:
\begin{quote}
``Right now you have to solve everything and combine it from the first search. In practice it goes: confirm, search again, confirm, search again.'' --- Attorney B
\end{quote}
Search results also change from query to query, making it difficult to retain promising candidates. Practitioners addressed this by manually maintaining collections of references:
\begin{quote}
``From each search I pick the few that stand out and put them in a folder. From the next search I pick numbers 2, 4, and 6 and add those\ldots{} Once about ten have piled up, I go through them one by one and wrap up.'' --- Attorney C
\end{quote}

\textbf{PP4. Every search judgment must be verifiable against source evidence.} A correspondence judgment must identify the relevant paragraph, preserve the source wording, and provide enough context to check its interpretation. Otherwise, practitioners must manually verify dates, bibliographic details, and substantive judgments. One attorney reported that this additional verification burden offset much of the time saved by automated search.

\textbf{PP5. Confidential materials must remain within the organization.} Unpublished invention disclosures and sensitive prosecution files cannot be submitted to external LLM services under the security restrictions described by participants. Consequently, externally hosted tools may be usable for public background research but not for confidential case-specific analysis, where practitioners particularly need assistance.

\textbf{PP6. Agentic search must complete within a reasonable time.} Multi-step search agents retrieve, read, and verify evidence sequentially, and individual requests can take minutes. Because practitioners search, review, and refine repeatedly, lengthy response times interrupt the workflow. In our expert study, patent attorneys said that they could wait up to about three minutes for findings they could review.

\textbf{PP7. Search must be grounded in the practitioner's own documents.} Practitioners begin with case files rather than standalone queries. These may include the target patent, invention disclosures, prosecution histories, related papers, and earlier search reports. Prosecution histories are particularly informative because they document rejected elements, amendments, and arguments distinguishing an invention from earlier references. In one observed case, a tool correctly extracted such information but did not use it to prioritize claim elements during search. Thus, accurately processing a document does not by itself guarantee that the search is grounded in it.

\textbf{PP8. Search results must become structured, reusable work products.} What practitioners deliver is structured: a claim chart mapping each claim element to references and paragraphs, a curated list of core references, and a search report. Chat-based tools return results as free text that scrolls away turn by turn, so practitioners copied findings into separate documents and reformatted them by hand, and kept their own reference folders outside the tool (see the PP3 quotation).

\clearpage
\addtocontents{toc}{\protect\AtlasShowTocSections}

\end{document}